%% file: main.tex
\def\cvprnonanonymous{1}
\documentclass[10pt,twocolumn,letterpaper]{article}

\ifdefined\cvprnonanonymous
  \usepackage[pagenumbers]{cvpr}
\else
  \usepackage[review]{cvpr}
\fi

\input{preamble}

\definecolor{cvprblue}{rgb}{0.21,0.49,0.74}
\usepackage[pagebackref,breaklinks,colorlinks,allcolors=cvprblue]{hyperref}

\usepackage[capitalize,nameinlink]{cleveref}

\input{metadata}
\ifdefined\cvprnonanonymous
  \input{public-title}
\fi

\begin{document}
\maketitle

\input{sections/00_abstract}

\begin{figure}[t]
  \centering
  \includegraphics[width=\columnwidth]{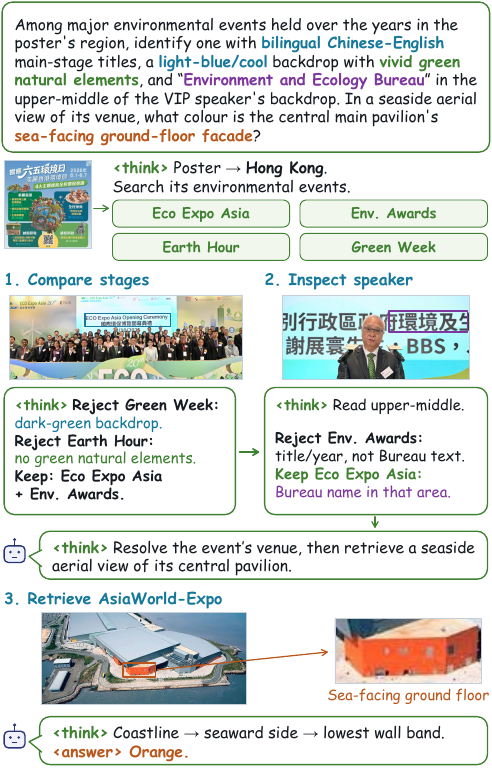}
  \caption{\textbf{Reasoning-in-the-Loop in CruxSearch.} Answering the query requires narrowing event candidates through visual constraints, identifying the selected event's venue, and locating its sea-facing ground-floor facade in an aerial view to read its colour.}
  \label{fig:paradigm}
\end{figure}

\begin{figure*}[t]
  \centering
  \includegraphics[width=\textwidth]{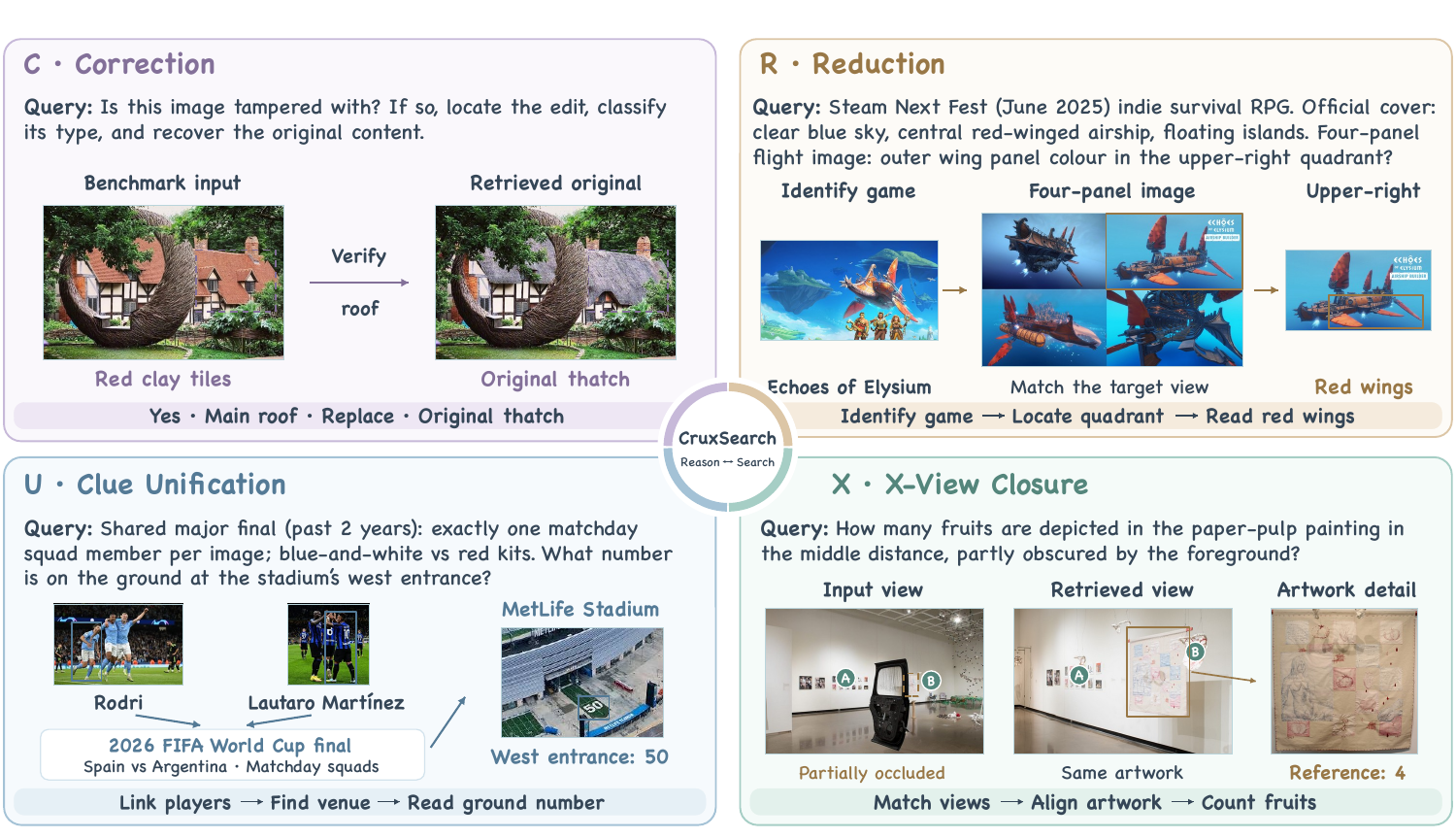}
  \caption{\textbf{CruxSearch and the \emph{Reasoning-in-the-Loop} paradigm.} Examples pair benchmark inputs with concise queries. \textbf{Correction (C)} verifies an edited cottage roof and recovers its original state. \textbf{Reduction (R)} identifies a game through visual constraints and reads the wing colour in the specified quadrant. \textbf{Clue Unification (U)} links Rodri and Lautaro Mart\'inez through the 2026 World Cup final squads to read 50 at MetLife Stadium's west entrance. \textbf{X-View Closure (X)} aligns gallery views to count fruit motifs on Hannah Babcock's \textit{Salt}~\cite{babcock2023salt}.}
  \label{fig:cruxsearch-overview}
\end{figure*}

\input{sections/01_introduction}

\input{sections/02_related_work}
\input{sections/03_method}
\input{sections/03_construction}
\input{sections/04_experiments}
\input{sections/06_conclusion}

\clearpage
\input{sections/07_llm_usage}
\ifshowreferences
  {
    \small
    \ifdefined\cvprnonanonymous
      \fontsize{9}{10.5}\selectfont
      \setlength{\bibsep}{0pt}
    \fi

\input{references}
  }
\fi

\ifdefined\cvprnonanonymous
  \clearpage
  \setcounter{dbltopnumber}{2}
  \setcounter{figure}{0}
  \setcounter{table}{0}
  \renewcommand{\thefigure}{S\arabic{figure}}
  \renewcommand{\thetable}{S\arabic{table}}
  \renewcommand{\theHfigure}{supp.\arabic{figure}}
  \renewcommand{\theHtable}{supp.\arabic{table}}
  \input{sections/90_supplementary}
\fi

\end{document}

%% file: preamble.tex
\usepackage{cuted}
\usepackage{currfile}
\usepackage{caption}
\usepackage{tabularx}
\usepackage{colortbl}
\newcolumntype{A}{>{\columncolor[RGB]{234,243,250}}r}
\usepackage{pifont}

%% file: metadata.tex
\newif\ifshowreferences
\showreferencestrue

\newcommand{\paperTitle}{CruxSearch: Benchmarking Reasoning-Intensive Multimodal Agentic Search}
\title{\paperTitle}

\author{%
\begin{tabular*}{.96\textwidth}{@{\extracolsep{\fill}}*{7}{c}@{}}
  \textbf{Minhao Sun}$^{1,*}$ & \textbf{Eric Tao}$^{2,*}$ &
  \textbf{Li Huang}$^{2,*}$ & \textbf{Liyan Liu}$^{2}$ &
  \textbf{Zhijing Wu}$^{1,\dagger}$ & \textbf{Xiaohan Yu}$^{2}$ & \textbf{Lang Mei}$^{2}$ \\
  \textbf{Chao Feng}$^{2}$ & \textbf{Jinchao Ma}$^{2}$ &
  \textbf{Sichen Kang}$^{2}$ & \textbf{Siyu Mo}$^{2}$ &
  \textbf{Ziao Ma}$^{1}$ & \textbf{Ying Wang}$^{2}$ & \textbf{Chong Chen}$^{2}$ \\[3pt]
  \multicolumn{7}{c}{\small $^{1}$Beijing Institute of Technology \quad $^{2}$Huawei}
\end{tabular*}}

%% file: public-title.tex
\usepackage{tikz}
\definecolor{projectink}{HTML}{233E53}
\definecolor{projectline}{HTML}{CCD8E0}
\definecolor{projecttint}{HTML}{F3F7F9}
\tikzset{project button/.style={
  rounded corners=7.5pt, draw=projectline, fill=projecttint, text=projectink,
  line width=.45pt, inner xsep=7pt, inner ysep=3pt, font=\sffamily\small,
  text height=1.55ex, text depth=.45ex}}

\newcommand{\projectwebsite}{%
  \href{https://cruxsearch.github.io}{%
    \begin{tikzpicture}[baseline=(address.base)]
      \node[project button] (address)
            {\hspace{12pt}Project Page\hspace*{10pt}};
      \begin{scope}[shift={([xshift=9pt]address.west)}, x=1pt, y=1pt,
                    draw=projectink, line width=.55pt]
        \draw (0,0) circle (3.7);
        \draw (0,0) ellipse (1.6 and 3.7);
        \draw (-3.7,0) -- (3.7,0);
      \end{scope}
      \begin{scope}[shift={([xshift=-8pt]address.east)}, x=1pt, y=1pt,
                    draw=projectink, line width=.65pt, line cap=round, line join=round]
        \draw (-2,-2) -- (2,2) -- (-1.5,2);
        \draw (2,2) -- (2,-1.5);
      \end{scope}
    \end{tikzpicture}}}

\newcommand{\resourcebutton}[1]{%
  \tikz[baseline=(label.base)]\node[project button,minimum width=36pt] (label) {#1};}

\makeatletter
\g@addto@macro\@thanks{\footnotetext[1]{Equal contribution.\quad $^{\dagger}$Corresponding author.}}
\renewcommand{\@maketitle}{%
  \newpage
  \begin{center}
    {\fontsize{15}{18}\selectfont\bfseries\@title\par}
    \vspace{6pt}
    {\@author\par}
    \vspace{6pt}
    \projectwebsite\hspace{5pt}%
    \href{https://github.com/cruxsearch/CruxSearch}{\resourcebutton{Code}}\hspace{5pt}%
    \href{https://huggingface.co/datasets/sunminhao/CruxSearch}{\resourcebutton{Data}}\par
  \end{center}}
\makeatother

%% file: sections/00_abstract.tex
\begin{abstract}
Multimodal search agents gather evidence from the open web and reason over incomplete observations. While recent benchmarks heavily involve image retrieval and inspection, visual evidence often serves as a superficial component rather than a driver for compositional or cross-modal validation reasoning. As a result, agents can succeed without intensive reasoning, leaving intermediate inference untested. To bridge this gap, we introduce \textbf{CruxSearch}, a benchmark of 223 tasks featuring a \emph{Reasoning-in-the-Loop} design that demands intensive reasoning throughout the search process. The benchmark spans four task families: \textbf{C}orrection, \textbf{R}eduction, Clue \textbf{U}nification, and \textbf{X}-View Closure. These tasks respectively involve correcting factual image edits through web-based verification, narrowing candidate sets via visual constraints, connecting independent clues through shared entities or events, and aligning complementary views. Experiments across 19 proprietary and open-source models show that current agents remain far from solving reasoning-intensive multimodal search, with even the top-performing Claude-Opus-5.5 achieving only 62.78\% accuracy. These results underscore persistent challenges in iterative visual seeking, candidate refinement, and cross-modal verification.

\end{abstract}

%% file: sections/01_introduction.tex
\section{Introduction}
\label{sec:introduction}

Multimodal search agents investigate visual questions by inspecting images, gathering evidence from the open web through iterative multimodal search, and synthesizing this evidence into a final answer \cite{liu2026weagentmmsearchnativetextvisioninteraction,yu2026m3searchermodularmultimodalinformation,chu2026redsearcherscalablecostefficientframework}. Recent benchmarks focus on tasks in which visual information is integral to this process. For example, MMSearch-Plus \cite{tao2026mmsearchplus} emphasizes fine-grained visual cues and source verification, BrowseComp-V\textsuperscript{3} \cite{zhang2026browsecomp} targets deep cross-modal multi-hop browsing, and VisBrowse-Bench (VisBrowse) \cite{zhang2026visbrowse} embeds web-native visual evidence within multi-hop chains to prevent text-only collapse. Most recently, InterLV-Search \cite{hou2026interlvsearch} evaluates interleaved search where intermediate textual and visual evidence conditions subsequent retrieval steps.

These benchmarks emphasize acquiring, inspecting, and using visual evidence to guide the search process. However, the presence of visual evidence does not necessarily entail substantial reasoning (\cref{tab:benchmark-comparison}).
Even within a complex search trajectory, an image may serve primarily as a cue for entity recognition or straightforward semantic interpretation, with subsequent reasoning operating without additional analysis.
We therefore focus on assessing the multimodal reasoning capabilities of MLLMs during long-horizon agentic search.
We introduce CruxSearch, a reasoning-intensive multimodal agentic benchmark. Guided by a \emph{Reasoning-in-the-Loop} task design principle, we explicitly construct tasks with nontrivial inferential bottlenecks around visual evidence.
Concretely, we categorize two complementary sources of reasoning cruxes.
The first, \textit{reasoning to acquire visual evidence}, concerns determining what visual evidence is needed and how to obtain it when the relevant cues are not readily accessible through simple web search. This requires assessing what the available evidence establishes, identifying unresolved information gaps, and deciding which objects, viewpoints, or search directions to pursue next. The second, \textit{reasoning over visual observations}, involves interpreting partial visual observations, cross-validating evidence, distinguishing among competing candidates, and inferring spatial or implicit relationships.
For example, stage design and speaker backdrops can each match several candidate events; identifying the target requires verifying both constraints against retrieved images to eliminate plausible alternatives (\cref{fig:paradigm}).

To operationalize these reasoning cruxes, we construct 223 tasks organized into four complementary task families (\cref{fig:cruxsearch-overview}).
Each family introduces a specific reasoning obstacle between the available evidence and the answer.
\textbf{Correction (C)} introduces a plausible local factual edit and asks agents to locate the alteration and recover the original content using external records.
\textbf{Reduction (R)} distinguishes a target from competing candidates through visually verifiable constraints.
\textbf{Clue Unification (U)} conceals a shared entity or event connecting two visual clues; recovering this connection provides an anchor for further retrieval.
\textbf{X-View Closure (X)} withholds a readable view of the queried detail and asks agents to locate the target in a complementary view through spatial correspondence.
We build tasks through model-assisted and manual workflows, grounding answers in external sources and screening candidates for shortcuts specific to each family. Reference-chain validation and manual review assess the solutions, with supporting evidence and construction records retained for auditing.

We evaluate nineteen recent proprietary and open-source models on CruxSearch, with Claude-Opus-5.5 achieving the highest accuracy of 62.78\%.
With the backbone model held fixed, CruxSearch shows the largest accuracy gains among the compared benchmarks for Qwen3.8-Max and GPT-6.1-sol, including a 15.70-point gain for Qwen3.8-Max from 4k to 256k, highlighting its reasoning-intensive nature.
Larger reasoning budgets improve clue unification and candidate reduction, while gains in factual verification and cross-view alignment vary across models.
Trajectory analysis associates resolved cruxes with higher answer accuracy and identifies shifts toward page retrieval, image cropping, and reverse-image search.

Our contributions are summarized as follows:
\begin{itemize}
  \item \textbf{Reasoning-in-the-Loop paradigm.} We formalize a task design principle where key visual evidence acquisition and critical clue inference both fundamentally depend on iterative, intensive reasoning.
  \item \textbf{CruxSearch benchmark.} We develop four construction pipelines to create 223 tasks across \textbf{C}orrection, \textbf{R}eduction, Clue \textbf{U}nification, and \textbf{X}-View Closure. To the best of our knowledge, CruxSearch is the first benchmark to jointly evaluate intensive reasoning and multi-branch multimodal search.
  \item \textbf{Diagnostic evaluation.} We evaluate 19 proprietary and open-source agents, revealing how reasoning budgets impact answer accuracy, crux resolution, and evidence acquisition across task families.
\end{itemize}

%% file: sections/02_related_work.tex
\section{Related Work}
\label{sec:related-work}

\paragraph{Multimodal search benchmarks.}
OK-VQA requires knowledge beyond image content~\cite{marino2019okvqa}, while InfoSeek targets fine-grained information about visual entities~\cite{chen2023infoseek}.
GAIA combines reasoning, multimodal inputs, and tool use~\cite{mialon2024gaia}, MMSearch evaluates query reformulation, reranking, and summarization~\cite{jiang2024mmsearch}, and MM-BrowseComp extends browsing evaluation to multimodal questions~\cite{li2025mmbrowsecomp}.
VDR-Bench filters textual and whole-image shortcuts~\cite{zeng2026vdrbench}, MMSearch-Plus emphasizes visual source verification~\cite{tao2026mmsearchplus}, and InterLV-Search uses intermediate visual observations to guide branching retrieval~\cite{hou2026interlvsearch}.
MiroEval assesses deep research processes and outcomes~\cite{ye2026miroeval}, while VistaHop tests repeated image inspection and long-horizon evidence traversal~\cite{he2026vistahop}.

\paragraph{Reasoning over multiple sources.}
HotpotQA annotates supporting facts across documents~\cite{yang2018hotpotqa}, and MuSiQue constructs connected multihop dependencies~\cite{trivedi2022musique}.
MultiModalQA combines text, tables, and images~\cite{talmor2021multimodalqa}; WebQA couples source selection with multihop answering over image or text evidence~\cite{chang2022webqa}.
MuirBench and MIRB evaluate reasoning over supplied images~\cite{wang2024muirbench,zhao2024mirb}, while DeepImageSearch retrieves image sets from visual histories~\cite{deng2026deepimagesearch}.
AVerImaTeC grounds image-text claim verification in web evidence~\cite{cao2025averimatec}, and MC-Search annotates multimodal retrieval chains~\cite{ning2026mcsearch}.
CruxSearch organizes tasks around factual correction, candidate reduction, clue unification, and cross-view alignment (\cref{tab:benchmark-comparison}), requiring intermediate conclusions to guide search or establish the answer.

\input{tables/benchmark_comparison}

\paragraph{Reasoning and training for search agents.}
ReAct interleaves reasoning with actions~\cite{yao2023react}, and IRCoT interleaves retrieval with chain-of-thought generation~\cite{trivedi2023interleaving}.
Search agents learn to acquire and integrate evidence across multiple reasoning steps through synthetic tasks, reinforcement learning, and distillation~\cite{jin2025searchr1,song2025r1searcher,mei2026searchart,tao2026race,sun2026isadistill,sun2026reliability}.
Visual-Seeker integrates active visual reasoning into search iterations~\cite{zhang2026visualseeker}.
Test-time scaling~\cite{snell2024scaling} and reinforcement learning for textual and visual reasoning~\cite{deepseek2025r1,huang2025visionr1} motivate evaluating reasoning effort in search.
CruxSearch measures how thinking budgets change accuracy, interaction length, and tool use across its four evidence operations.

%% file: tables/benchmark_comparison.tex
\begin{table*}[t]
\centering
\newsavebox{\benchmarkcomparisonbox}
\begin{lrbox}{\benchmarkcomparisonbox}
\begin{minipage}[c]{0.61\textwidth}
\centering\footnotesize
\setlength{\tabcolsep}{1.8pt}\renewcommand{\arraystretch}{1.16}
\newcommand{\yes}{\textcolor[RGB]{36,125,82}{\ding{51}}}
\newcommand{\no}{\textcolor[RGB]{184,62,62}{\ding{55}}}
\newcommand{\comparisonhead}[1]{{\fontsize{7.5}{8.5}\selectfont\shortstack{#1}}}
\begin{tabularx}{\linewidth}{@{}l>{\hsize=0.94\hsize\centering\arraybackslash}X>{\hsize=1.14\hsize\centering\arraybackslash}X*{4}{>{\hsize=0.98\hsize\centering\arraybackslash}X}@{}}
\toprule
& \multicolumn{2}{c}{\textbf{Search setting}}
& \multicolumn{4}{c}{\textbf{Evidence operation}} \\
\cmidrule{2-7}
\textbf{Benchmark} & \comparisonhead{Open-web\\search} & \comparisonhead{Multi-branch\\search} & \comparisonhead{Factual\\correction} & \comparisonhead{Candidate\\reduction} & \comparisonhead{Clue\\unification} & \comparisonhead{Cross-view\\alignment} \\
\midrule
MMSearch~\cite{jiang2024mmsearch} & \yes & \no & \no & \no & \no & \no \\
MMBC~\cite{li2025mmbrowsecomp} & \yes & \no & \no & \no & \no & \no \\
VDR-Bench~\cite{zeng2026vdrbench} & \yes & \no & \no & \no & \no & \no \\
MMSearch-Plus~\cite{tao2026mmsearchplus} & \yes & \no & \no & \yes & \no & \no \\
MC-Search~\cite{ning2026mcsearch} & \no & \yes & \no & \yes & \no & \no \\
InterLV-Search~\cite{hou2026interlvsearch} & \yes & \yes & \no & \yes & \no & \no \\
\midrule
\rowcolor[gray]{0.94}
\textbf{CruxSearch (ours)} & \yes & \yes & \yes & \yes & \yes & \yes \\
\bottomrule
\end{tabularx}
\end{minipage}
\end{lrbox}
\begin{minipage}[c]{0.55\textwidth}
\centering
\caption{Search settings and evidence operations across benchmarks. \textcolor[RGB]{36,125,82}{\ding{51}} / \textcolor[RGB]{184,62,62}{\ding{55}}: task requirement specified / not specified in the original paper.}
\label{tab:benchmark-comparison}
\resizebox{\linewidth}{!}{\usebox{\benchmarkcomparisonbox}}
\end{minipage}\hspace{0.018\textwidth}%
\begin{minipage}[c]{0.333\textwidth}
\centering
\includegraphics[width=\linewidth,height=0.9\dimexpr\ht\benchmarkcomparisonbox+\dp\benchmarkcomparisonbox\relax,keepaspectratio]{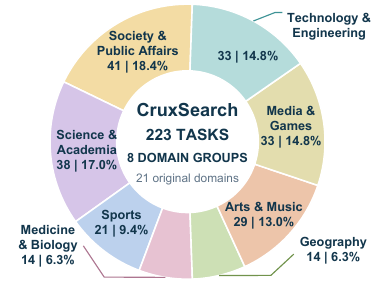}
\captionof{figure}{CruxSearch spans eight domain groups, aggregating 21 source labels across 223 tasks.}
\label{fig:domain-composition}
\end{minipage}%
\end{table*}

%% file: sections/03_method.tex
\section{Task Formulation}
\label{sec:benchmark}
\label{sec:task-targets}

Each CruxSearch task provides a question and any accompanying images.
The agent searches the open web, visits sources, and inspects images, using the evidence collected so far to choose subsequent queries and interpret new results.
The four task families require distinct intermediate conclusions that direct further retrieval or connect retrieved evidence to the answer (\cref{fig:cruxsearch-overview}).

\subsection{Correction (C)}
The input image $I_{\mathrm{edit}}$ contains a localized change to an externally documented fact, such as an architectural element.
The agent uses the question and visible context to search for records of the depicted subject.
It verifies that retrieved records concern the same subject and establish the relevant attribute's factual state.
Matching this evidence to the image region localizes the manipulation and recovers the original content.
The answer specifies edit presence, location, operation, and the verified original value $y_{\mathrm{true}}$.

\subsection{Reduction (R)}
An initial clue defines an ambiguous candidate pool $\mathcal{C}_0 = \{c_1, \dots, c_m\}$, where multiple entities share the same general visual appearance or venue context.
The task provides visual constraints $v_1, \dots, v_n$ that must be evaluated against retrieved candidate-specific evidence $E_i(c)$, yielding
\begin{equation}
  \mathcal{C}_i = \bigl\{c \in \mathcal{C}_{i-1} \bigm| \operatorname{Verify}(E_i(c), v_i) = 1\bigr\}.
\end{equation}
The state update tracks candidate elimination, contracting the pool until a unique target $c^*$ remains, with $\mathcal{C}_n = \{c^*\}$.
Subsequent search actions retrieve targeted imagery of $c^*$ to answer the visual question.

\subsection{Clue Unification (U)}
Two distinct input images $I_1$ and $I_2$ provide separate starting clues.
Let $S(I_j)$ denote the set of entities or events compatible with clue $I_j$ and its associated search trajectory.
The two branches jointly identify an unmentioned intersection entity or hub $H$ satisfying
\begin{equation}
  H \in S(I_1) \cap S(I_2), \qquad H \rightarrow I_{\mathrm{target}} \rightarrow y.
\end{equation}
Resolving $H$ updates the search state from tracking separate entities to issuing directed queries for the shared event or venue.
From $H$, the agent retrieves downstream imagery $I_{\mathrm{target}}$ to extract the answer detail $y$.

\subsection{X-View Closure (X)}
The input view $V_1$ depicts a target object or location whose requested detail is occluded, out of frame, or unreadable.
The agent searches for complementary views and checks candidate images for scene identity and visibility of the requested detail.
For a retrieved view $V_2$ of the same physical instance and scene, persistent landmarks and spatial layout establish a correspondence $\Phi$ that locates the queried region in $V_2$:
\begin{equation}
  y = \operatorname{Read}\bigl(V_2, \Phi(V_1, V_2)\bigr).
\end{equation}

%% file: sections/03_construction.tex
\section{Benchmark Construction}
\label{sec:construction}

\begin{figure*}[t]
 \centering
 \includegraphics[width=\textwidth]{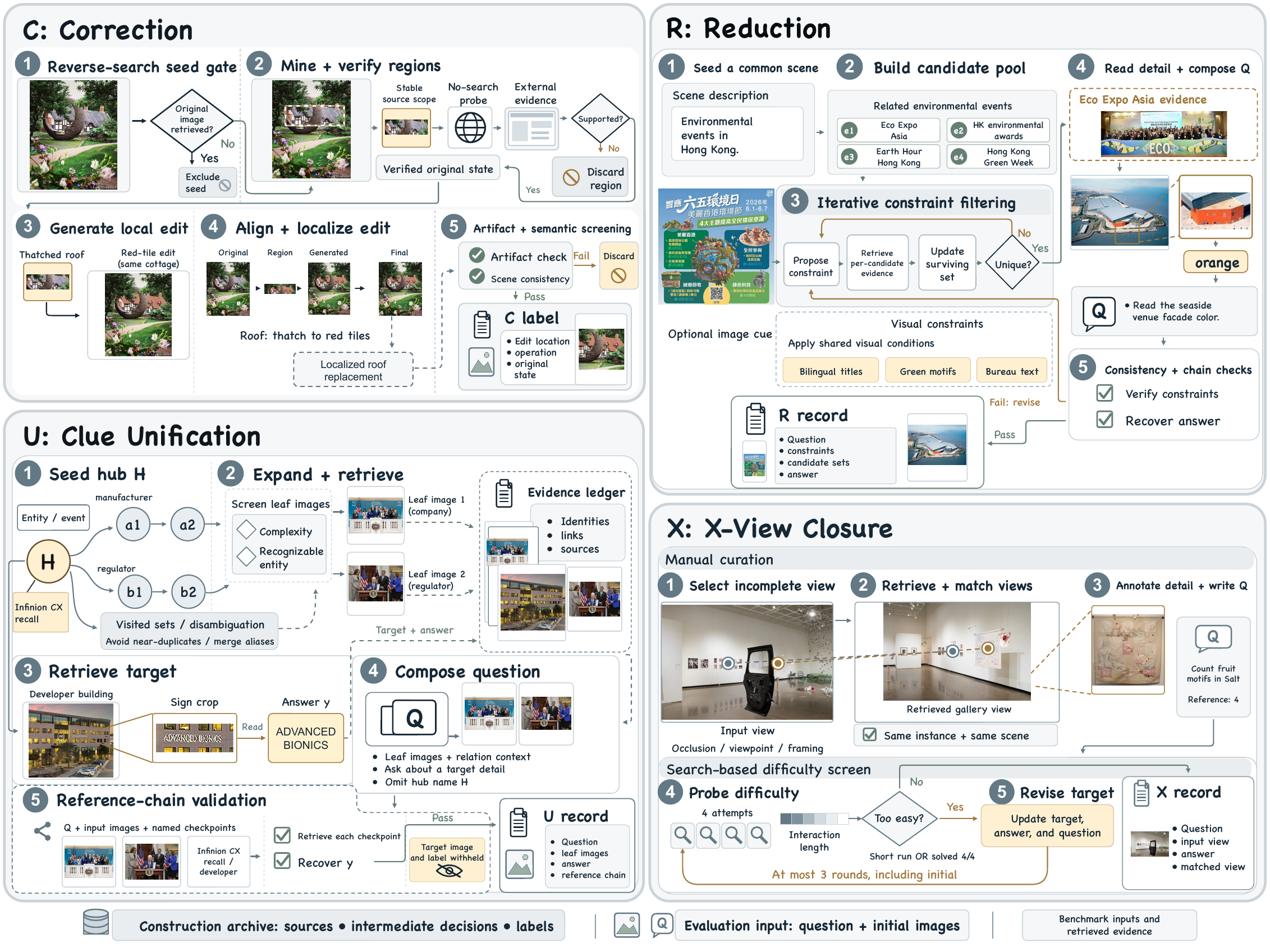}
 \caption{Four construction procedures establish distinct evidence dependencies. C changes a source-supported fact, R retains competing candidates until visual constraints separate them, U masks a shared hub, and X withholds the answer-bearing view. C screens local edits, R and U validate reference chains, and X checks cross-view correspondence and search difficulty.}
 \label{fig:construction}
\end{figure*}

Each pipeline starts from a source-supported target and constructs the evidence relation needed to recover it (\cref{fig:construction}).
Correction, Reduction, and Clue Unification use model-assisted pipelines with retained retrieval records and intermediate decisions.
X-View Closure uses manual image selection, correspondence checks, and answer annotation.
Construction records supply reference evidence for task validation; evaluation agents receive the question and its initial image attachments.

\subsection{Correction}
Reverse image search screens seeds that would directly retrieve the original, and local elements are mined only where a stable source scope exists and the original content is not recoverable without search.
A retrieval agent then fixes each surviving element's original state from external evidence, so counterfactual edits are applied only to source-supported facts.

A feathered mask $M$ localizes the generated edit:
\[
I_{\mathrm{edit}}=M\odot I_{\mathrm{gen}}+(1-M)\odot I_{\mathrm{raw}}.
\]
Artifact and semantic probes reject visual defects and conspicuous inconsistencies to preserve the need for external verification.
The label specifies edit presence, location, operation, and the verified original state.

\subsection{Reduction}
An initial scene seed anchors constraint-driven elimination: the pipeline retrieves a representative event poster, generates visually testable constraints, and gathers candidate-specific evidence at each stage until the surviving set isolates one target whose imagery supplies the answer.
For example, a Hong Kong environmental-event poster anchors a search whose bilingual title, backdrop color, and bureau text identify Eco Expo Asia, after which a venue search retrieves the facade detail the question asks about.
Evidence-answer consistency checks trigger revision when a constraint or answer conflicts with its source, and a final reference-chain validator replays the reduction and recovers the answer.

\subsection{Clue Unification}
Instances are built outward from a central entity or event $H$: web retrieval traces entities connected to $H$ through relations across two branches, while visited-entity sets and disambiguating context suppress cycles and accidental cross-branch links.
Candidate leaf photographs are screened for visual complexity, identity, and consistency.
A separate search from $H$ locates a target entity and an answer-bearing image whose answer is a stable localized detail such as text, a number, or a color.
The question combines the branch relations with this final visual query but omits the name of $H$, so construction proceeds outward from the hub while solving proceeds inward from the images.

A validation agent receives the question, the initial images, and a reference chain with named checkpoints; it must retrieve evidence for each checkpoint and recover the answer without seeing the target image or label.
Validation succeeds when every checkpoint passes and the recovered answer matches.

\input{tables/main_results}

\subsection{X-View Closure}
X-View Closure comprises 17 instances requiring cross-view spatial correspondence.
Annotators select a scene in which a localized question cannot be answered from the input view because of occlusion, viewing angle, or framing.
They retrieve another photograph of the same instance and scene, match the target through persistent landmarks, and record a clearly visible answer detail.
The question locates the target in the input view without exposing that detail.

A Qwen3.8-Max search probe assesses candidate difficulty across four attempts, filtering questions solved in too few turns or in all four attempts.
Annotators can revise a question by selecting another target in the same seed image across at most three construction rounds, while manual correspondence checks establish the reference label.

\subsection{Human Verification}
Fifteen experts with PhDs verify every task, whether constructed automatically or manually.
Each task package contains the question, input images, reference answer, complete search trajectory, and subgoals with supporting webpages or image regions.
Reviewers other than the task creators use evaluation tools to revisit key sources and reproduce the inferences, recording answers before comparing them with the reference answers.
They check ambiguity, alternative answers, and shortcuts that leak answers or bypass the crux, while accepting valid alternative paths.
Flagged tasks are revised and reverified before inclusion.

\subsection{Quality Control and Dataset Composition}
Checks target directly recoverable originals or conspicuous edits (C), nonselective constraints (R), disclosed hubs (U), and directly visible answers (X).
The automatic construction pipeline starts from 425 seeds, produces 931 candidate groups, attaches questions to 699, and records 342 successful reference-chain validations.
The benchmark contains 200 automatically and 23 manually constructed tasks.

The 223 tasks comprise 59 Correction, 53 Reduction, 94 Clue Unification, and 17 X-View Closure instances over eight domain groups aggregated from 21 source labels (\cref{fig:domain-composition}), of which 192 include input images and 31 are text-only.
Further details are provided in the supplementary material.

%% file: tables/main_results.tex
\begin{table*}[t]
\centering
\newcommand{\modelicon}[1]{\makebox[1.25em][c]{\raisebox{-0.12em}{\includegraphics[width=0.95em,height=0.95em,keepaspectratio]{fig/model_icons/#1.pdf}}}\hspace{0.25em}}
\newsavebox{\mainresultsbox}
\begin{lrbox}{\mainresultsbox}
\begin{minipage}[c]{0.66\textwidth}
\centering\fontsize{7.2}{8.6}\selectfont
\setlength{\tabcolsep}{1.2pt}
\renewcommand{\arraystretch}{1.05}
\begin{tabular*}{\linewidth}{@{\extracolsep{\fill}}l Ar|Ar Ar Ar Ar@{}}
\toprule
& \multicolumn{2}{c}{\raisebox{4pt}{\textbf{Overall}}} & \multicolumn{2}{c}{\raisebox{4pt}{\textbf{Correction (C)}}} & \multicolumn{2}{c}{\raisebox{4pt}{\textbf{Reduction (R)}}} & \multicolumn{2}{c}{\shortstack{\textbf{Clue}\\\textbf{Unification (U)}}} & \multicolumn{2}{c}{\shortstack{\textbf{X-View}\\\textbf{Closure (X)}}} \\
\cmidrule(lr){2-3}\cmidrule(lr){4-5}\cmidrule(lr){6-7}\cmidrule(lr){8-9}\cmidrule(lr){10-11}
\multicolumn{1}{c}{\raisebox{10.5pt}[0pt][0pt]{\textbf{Model}}} & \textbf{Acc} & \textbf{Turn} & \textbf{Acc} & \textbf{Turn} & \textbf{Acc} & \textbf{Turn} & \textbf{Acc} & \textbf{Turn} & \textbf{Acc} & \textbf{Turn} \\
\midrule
\rowcolor[rgb]{0.95,0.95,1.0}
\multicolumn{11}{l}{\textbf{Closed-source models}} \\
\modelicon{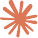} Claude-Opus-5.5 & \textbf{62.78} & 32.7 & \textbf{52.54} & 32.8 & 66.04 & 33.5 & 67.02 & 31.3 & \textbf{64.71} & 36.8 \\
\modelicon{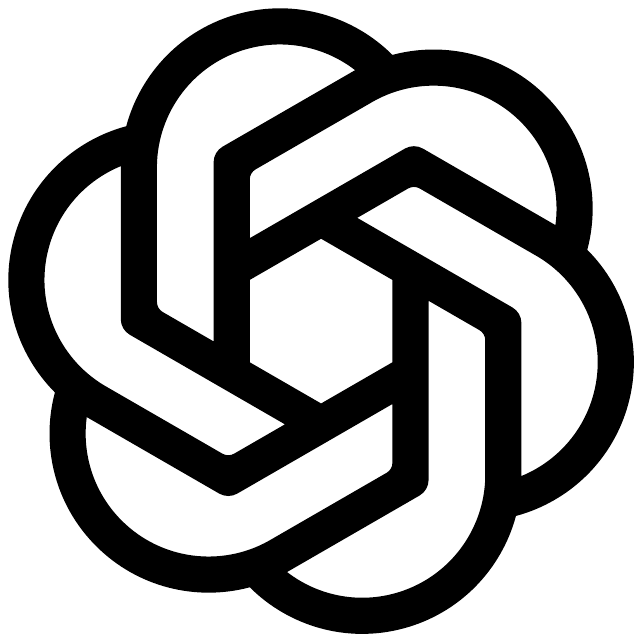} GPT-6.1-sol & 61.88 & 19.7 & 47.46 & 16.6 & 62.26 & 21.6 & \textbf{71.28} & 20.9 & 58.82 & 18.5 \\
\modelicon{openai} GPT-6-sol & 52.91 & 17.7 & 32.20 & 10.2 & 52.83 & 19.6 & 69.15 & 21.5 & 35.29 & 18.8 \\
\modelicon{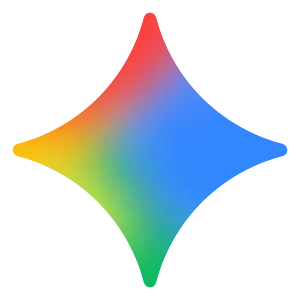} Gemini-3.8-Flash & 50.22 & 37.2 & 33.90 & 30.9 & 62.26 & 38.6 & 53.19 & 40.8 & 52.94 & 36.5 \\
\modelicon{claude} Claude-Sonnet-5.5 & 49.33 & 45.5 & 45.76 & 42.3 & 56.60 & 46.4 & 48.94 & 47.4 & 41.18 & 45.6 \\
\modelicon{gemini} Gemini-3.5-Flash & 48.43 & 36.7 & 42.37 & 29.5 & 52.83 & 39.2 & 51.06 & 41.0 & 41.18 & 28.8 \\
\modelicon{openai} GPT-5.6-sol & 47.09 & 13.7 & 20.34 & 10.0 & 60.38 & 12.1 & 57.45 & 17.5 & 41.18 & 11.5 \\
\modelicon{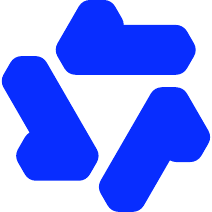} Qwen3.8-Max & 47.09 & 19.5 & 28.81 & 12.6 & 58.49 & 20.1 & 54.26 & 24.1 & 35.29 & 17.2 \\
\modelicon{qwen} Qwen3.8-Flash & 41.70 & 27.1 & 37.29 & 16.5 & 54.72 & 27.6 & 37.23 & 34.4 & 41.18 & 23.3 \\
\modelicon{claude} Claude-Haiku-5.5 & 41.26 & 47.4 & 20.34 & 48.4 & 56.60 & 46.2 & 46.81 & 47.4 & 35.29 & 47.9 \\
\modelicon{gemini} Gemini-3.1-Pro & 38.12 & 26.2 & 23.73 & 18.4 & 45.28 & 30.9 & 43.62 & 28.3 & 35.29 & 26.9 \\
\modelicon{qwen} Qwen3.7-Plus & 27.35 & 20.8 & 6.78 & 9.3 & 41.51 & 22.9 & 30.85 & 27.7 & 35.29 & 16.7 \\
\addlinespace[3pt]
\rowcolor[rgb]{0.95,0.95,1.0}
\multicolumn{11}{l}{\textbf{Open-source models}} \\
\modelicon{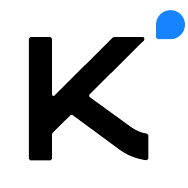} Kimi-k3 & 51.12 & 22.5 & 30.51 & 15.7 & \textbf{69.81} & 25.6 & 53.19 & 25.9 & 52.94 & 21.2 \\
\modelicon{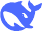} DeepSeek-v4.1-Flash-1017 & 45.74 & 39.4 & 25.42 & 39.6 & 50.94 & 39.0 & 56.38 & 40.2 & 41.18 & 35.0 \\
\modelicon{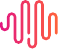} MiniMax-M3.1-Flash & 38.57 & 35.3 & 10.17 & 41.1 & 58.49 & 29.8 & 46.81 & 34.2 & 29.41 & 35.5 \\
\modelicon{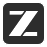} GLM-5.3-Flash & 36.77 & 31.7 & 16.95 & 26.1 & 54.72 & 33.7 & 39.36 & 34.7 & 35.29 & 31.3 \\
\modelicon{qwen} Qwen3.8-27B & 36.32 & 18.7 & 13.56 & 14.3 & 52.83 & 20.7 & 38.30 & 20.9 & 52.94 & 16.7 \\
\modelicon{qwen} Qwen3.5-397B-A17B & 23.77 & 19.6 & 11.86 & 12.0 & 37.74 & 22.0 & 23.40 & 23.8 & 23.53 & 21.1 \\
\modelicon{qwen} Qwen3.5-27B & 19.28 & 23.6 & 8.47 & 10.4 & 30.19 & 27.0 & 21.28 & 31.1 & 11.76 & 11.1 \\
\bottomrule
\end{tabular*}
\end{minipage}
\end{lrbox}
\begin{minipage}[c]{0.66\textwidth}
\centering
\caption{Accuracy (\%) and mean turns per task on CruxSearch. Bold marks the best accuracy per column.}
\label{tab:main-results}
\usebox{\mainresultsbox}
\end{minipage}\hfill
\begin{minipage}[c]{0.32\textwidth}
\centering
\includegraphics[width=\linewidth]{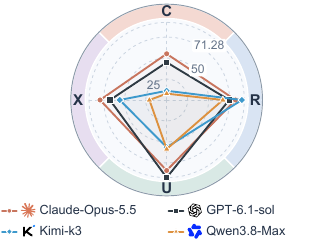}
\captionof{figure}{Accuracy across task families (\%).}
\label{fig:task-family-accuracy}
\vspace{6pt}
\captionof{table}{Failure-category distributions (\%).}
\label{tab:failure-distribution}
\includegraphics[width=\linewidth]{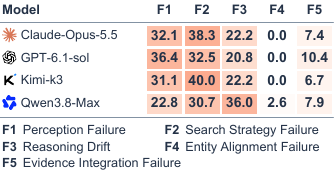}
\end{minipage}
\end{table*}

%% file: sections/04_experiments.tex
\section{Experiments}
\label{sec:experiments}

\begin{figure}[t]
  \centering
  \includegraphics[width=0.88\columnwidth]{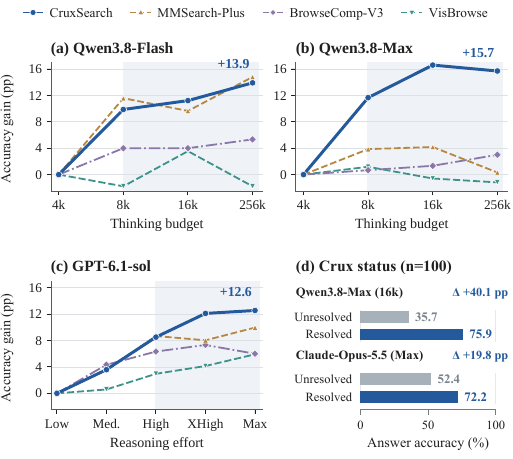}
  \caption{Reasoning gains across benchmarks (a--c) and within-model accuracy by crux status on the same 100 R/U tasks (d); $\Delta$ is resolved minus unresolved accuracy.}
  \label{fig:budget-analysis}
\end{figure}

\input{tables/budget_scaling}

\begin{figure}[t]
  \centering
  \includegraphics[width=\columnwidth]{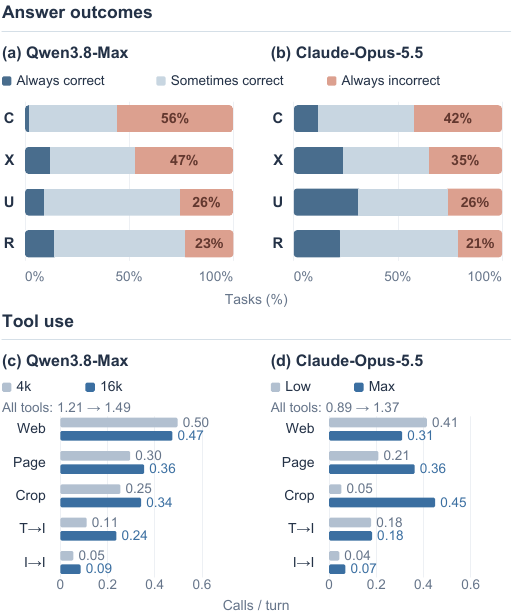}
  \caption{Answer outcomes (a, b) and tool calls per turn (c, d). Outcome sweeps use No thinking/4k/8k/16k for Qwen3.8-Max and Low/Medium/Max for Claude-Opus-5.5; percentages mark tasks never solved. Web, Page, Crop, T$\to$I, and I$\to$I denote web search, page retrieval, image cropping, text-to-image search, and reverse-image search.}
  \label{fig:cross-model}
\end{figure}

\subsection{Experimental Setup}
\paragraph{Models and agent interface.}
We evaluate nineteen model configurations spanning GPT~\cite{openai_models}, Claude~\cite{anthropic_models}, Qwen~\cite{qwen_models}, Kimi~\cite{moonshot_models}, MiniMax~\cite{minimax_models}, DeepSeek~\cite{deepseek_models}, GLM~\cite{zai_models}, and Gemini~\cite{google_models} endpoints under a shared 50-turn multimodal search interface.
We follow a ReAct \cite{yao2023react} framework with tools including web search, webpage fetch and summarization, text-to-image search, reverse image search, and image cropping.
The shared prompt instructs agents to plan before tool calls, inspect returned evidence, and place final answers inside dedicated tags.
Tool specifications and evaluation details appear in the supplement.

\paragraph{Scoring and metrics.}
We score extracted answers against reference solutions with a DeepSeek-v4.1-Flash judge~\cite{zheng2023judging}, using greedy decoding (temperature 0).
For C, judgments verify the four requested components against reference tuples, and for R, U, and X, judgments verify semantic equivalence with reference answers.
We report overall accuracy across all 223 benchmark tasks and family-specific accuracy, using the full task count in each category as its denominator.
We measure per-task execution cost by mean interaction turns and mean reasoning tokens.
The supplementary cost analysis additionally reports completion tokens.

\paragraph{Thinking-budget settings.}
We evaluate Qwen3.8-Max, Qwen3.8-Flash, and GPT-6.1-sol across four benchmarks: CruxSearch, MMSearch-Plus (311 tasks), BrowseComp-V3 (300 tasks), and VisBrowse-Bench (169 tasks), comparing their performance under different reasoning configurations. For Qwen3.8-Max and Qwen3.8-Flash, we evaluate No thinking and four thinking budgets (4k, 8k, 16k, and 256k tokens). For both models, the 4k, 16k, and 256k budgets correspond to Low, Medium, and XHigh reasoning effort, respectively, while the 8k budget is specified directly as a token allowance. GPT-6.1-sol is evaluated at five reasoning-effort settings, ranging from Low to Max. In addition, we conduct separate evaluations of MiniMax-M3.1-Flash and Claude-Opus-5.5 on CruxSearch, testing five reasoning-effort settings for MiniMax-M3.1-Flash and three settings (Low, Medium, and Max) for Claude-Opus-5.5. CruxSearch evaluations use a 50-turn limit; interaction limits for the cross-benchmark comparisons are specified in the supplement.

\subsection{Main Results}
\label{sec:main-results}
\paragraph{Overall performance remains limited.}
Among the configurations in \cref{tab:main-results}, Claude-Opus-5.5 achieves the highest overall accuracy of 62.78\%, solving 140 of 223 tasks.
GPT-6.1-sol follows at 61.88\%, while Kimi-k3 leads the open-source models at 51.12\%.
Claude-Opus-5.5 and GPT-6.1-sol use an average of 32.7 and 19.7 interaction turns, respectively.
Even the strongest configuration leaves more than one-third of CruxSearch tasks unsolved.

\paragraph{Task-family profiles differ across models.}
Within the configurations reported in \cref{tab:main-results}, Claude-Opus-5.5 leads Correction and X-View Closure at 52.54\% and 64.71\%, Kimi-k3 leads Reduction at 69.81\%, and GPT-6.1-sol leads Clue Unification at 71.28\% (\cref{fig:task-family-accuracy}).

\subsection{Thinking Budget Analysis}
\paragraph{CruxSearch is highly sensitive to increased reasoning.}
CruxSearch exhibits the largest accuracy gains among the four benchmarks for both Qwen3.8-Max and GPT-6.1-sol (\cref{fig:budget-analysis}a--c).
For Qwen3.8-Max, increasing the thinking budget from 4k to 256k improves accuracy by 15.70 percentage points (pp) on CruxSearch, substantially exceeding the gains of 0.32 on MMSearch-Plus and 3.00 on BrowseComp-V3, while VisBrowse declines by 1.19 points.
Similarly, raising GPT-6.1-sol from Low to Max effort yields a 12.56-point gain on CruxSearch, compared with 9.97 on MMSearch-Plus, 6.00 on BrowseComp-V3, and 5.92 on VisBrowse.
Qwen3.8-Flash also shows a substantial 4k-to-256k gain of 13.90 points on CruxSearch, close to the 14.80-point gain on MMSearch-Plus and well above the changes of 5.34 on BrowseComp-V3 and $-1.77$ on VisBrowse.
These within-model comparisons highlight CruxSearch's sensitivity to increased reasoning budgets and effort across multiple backbones.

\paragraph{Reasoning gains vary across task families.}
All five models improve on Reduction and Clue Unification under the endpoint comparisons in \cref{tab:budget}: 4k to 256k for the Qwen models and Low to Max for the remaining models.
The effects on Correction and X-View Closure depend on both the model and the reasoning setting.
On Correction, Claude-Opus-5.5 improves from 20.34\% at Low to 52.54\% at Max, while MiniMax-M3.1-Flash remains at 10.17\% at both endpoints.
Higher effort can also reduce family-level accuracy: GPT-6.1-sol peaks at Extra High on Correction and X-View Closure, reaching 52.54\% and 70.59\%, respectively, before dropping to 47.46\% and 58.82\% at Max.

\paragraph{Crux resolution tracks answer accuracy.}
On a shared random sample of 100 R/U tasks, trajectories with resolved cruxes have 40.1 and 19.8 points higher answer accuracy for Qwen3.8-Max (16k) and Claude-Opus-5.5 (Max), respectively (\cref{fig:budget-analysis}d; annotation criteria in the supplement).
Identifying the intermediate entity supplies an anchor for downstream retrieval, but resolved trajectories can still fail to extract the requested visual detail.
This separates progress in directing search from final answer correctness.

\paragraph{Reasoning changes evidence use and interaction costs.}
Both models increase page retrieval, image cropping, and reverse-image search per turn while issuing fewer web queries (\cref{fig:cross-model}c,d).
Cropping becomes Claude-Opus-5.5's most frequent tool at Max effort, whereas web search remains the most frequent for Qwen3.8-Max at 16k.
The shift allocates more interaction to source content and localized visual evidence.
The interaction cost of budget scaling differs across models (\cref{tab:budget}): Claude-Opus-5.5's Low-to-Max gain accompanies longer trajectories, while Qwen3.8-Max improves from 4k to 256k with fewer turns.
Reasoning-token use rises for both, separating inference cost from the number of interaction turns.

\subsection{Failure Mode Analysis}
Failures span both evidence acquisition and interpretation.
We classify 362 incorrect responses from four models, using a 256k-token budget for Qwen3.8-Max (\cref{tab:failure-distribution}; annotation protocol in the supplement).
Search-strategy failures are most frequent for Claude-Opus-5.5 and Kimi-k3, while perception failures lead for GPT-6.1-sol and reasoning drift for Qwen3.8-Max.
These profiles locate distinct breakdowns in choosing relevant evidence, reading observations, and maintaining conclusions grounded in that evidence.
Correction and X-View Closure have the highest fractions of tasks unsolved across No thinking/4k/8k/16k for Qwen3.8-Max and across Low/Medium/Max for Claude-Opus-5.5 (\cref{fig:cross-model}a,b).

\paragraph{Correction requires aligning factual evidence with the edited region.}
Claude-Opus-5.5's Low-to-Max gains occur mainly after edit detection: trajectories that identify both the region and original content increase from 17 to 37, while the number incorrectly declaring the image unedited remains five.
Additional reasoning improves localization and factual recovery much more than the initial edit judgment.
Qwen3.8-Max still declares 16 edited images unedited at 16k, averaging 30.2 tool calls on these trajectories.
Substantial tool use can therefore coexist with an incorrect factual judgment; the unresolved step is using external records to establish a discrepancy in the input image.

%% file: tables/budget_scaling.tex
\begin{table*}[t]
\centering\scriptsize
\newcommand{\budgetmodelicon}[1]{\makebox[1.25em][c]{\raisebox{-0.12em}{\includegraphics[width=0.95em,height=0.95em,keepaspectratio]{fig/model_icons/#1.pdf}}}\hspace{0.25em}}
\caption{Accuracy (\%), mean turns, and mean reasoning tokens (Tok., thousands) by reasoning setting on CruxSearch. Accuracy changes are in percentage points. Bold marks each model's best accuracy per column.}
\label{tab:budget}
\setlength{\tabcolsep}{3.0pt}
\renewcommand{\arraystretch}{0.95}
\begin{tabular*}{\textwidth}{@{\extracolsep{\fill}}ll Arr !{\hspace{6pt}} rrr rrr rrr rrr@{}}
\toprule
& & \multicolumn{3}{c}{\textbf{Overall}} & \multicolumn{3}{c}{\textbf{Correction (C)}} & \multicolumn{3}{c}{\textbf{Reduction (R)}} & \multicolumn{3}{c}{\textbf{Unification (U)}} & \multicolumn{3}{c}{\textbf{X-View (X)}} \\
\cmidrule(lr){3-5}\cmidrule(lr){6-8}\cmidrule(lr){9-11}\cmidrule(lr){12-14}\cmidrule(lr){15-17}
\textbf{Model} & \textbf{Setting} & \textbf{Acc} & \textbf{Turn} & \textbf{Tok.} & \textbf{Acc} & \textbf{Turn} & \textbf{Tok.} & \textbf{Acc} & \textbf{Turn} & \textbf{Tok.} & \textbf{Acc} & \textbf{Turn} & \textbf{Tok.} & \textbf{Acc} & \textbf{Turn} & \textbf{Tok.} \\
\midrule
\rowcolor[gray]{0.94}\multicolumn{17}{@{}l}{\budgetmodelicon{openai} \textbf{GPT-6.1-sol}} \\
& Low & 49.33 & 15.19 & 1.2 & 38.98 & 6.80 & 0.2 & 52.83 & 17.83 & 0.9 & 56.38 & 19.47 & 2.1 & 35.29 & 12.47 & 0.5 \\
& Medium & 52.91 & 18.65 & 2.3 & 40.68 & 10.07 & 0.6 & 47.17 & 21.51 & 1.9 & 64.89 & 23.09 & 3.9 & 47.06 & 14.94 & 1.2 \\
& High & 57.85 & 20.06 & 4.7 & 47.46 & 12.88 & 2.6 & 60.38 & 24.13 & 4.6 & 64.89 & 23.16 & 6.4 & 47.06 & 15.76 & 2.9 \\
& Extra High & 61.43 & 19.98 & 6.7 & \textbf{52.54} & 14.24 & 4.7 & 56.60 & 24.68 & 7.0 & 68.09 & 21.82 & 8.1 & \textbf{70.59} & 15.88 & 5.2 \\
& Max & \textbf{61.88} & 19.71 & 12.1 & 47.46 & 16.56 & 10.9 & \textbf{62.26} & 21.64 & 10.9 & \textbf{71.28} & 20.94 & 13.9 & 58.82 & 18.53 & 10.0 \\
& $\Delta_{\text{Low}\to\text{Max}}$ & +12.56 & +4.52 & +10.9 & +8.47 & +9.76 & +10.6 & +9.43 & +3.81 & +10.0 & +14.89 & +1.48 & +11.8 & +23.53 & +6.06 & +9.5 \\
\rowcolor[gray]{0.94}\multicolumn{17}{@{}l}{\budgetmodelicon{qwen} \textbf{Qwen3.8-Max}} \\
& No thinking & 23.32 & 15.34 & 0.0 & 16.95 & 9.98 & 0.0 & 20.75 & 22.34 & 0.0 & 25.53 & 15.42 & 0.0 & \textbf{41.18} & 11.65 & 0.0 \\
& 4k & 30.49 & 24.61 & 35.9 & 22.03 & 13.78 & 18.0 & 33.96 & 26.31 & 33.8 & 34.04 & 31.85 & 52.1 & 29.41 & 17.65 & 15.5 \\
& 8k & 42.15 & 17.21 & 39.5 & 28.81 & 10.83 & 27.8 & 47.17 & 14.65 & 27.7 & 47.87 & 23.27 & 54.3 & \textbf{41.18} & 13.18 & 32.6 \\
& 16k & \textbf{47.09} & 19.55 & 42.5 & 28.81 & 12.59 & 30.0 & 58.49 & 20.06 & 31.4 & \textbf{54.26} & 24.13 & 56.9 & 35.29 & 17.18 & 38.0 \\
& 256k & 46.19 & 18.48 & 42.3 & \textbf{32.20} & 11.12 & 27.9 & \textbf{62.26} & 18.00 & 33.3 & 47.87 & 24.18 & 58.4 & 35.29 & 15.00 & 33.3 \\
& $\Delta_{\text{4k}\to\text{256k}}$ & +15.70 & $-$6.12 & +6.4 & +10.17 & $-$2.66 & +9.9 & +28.30 & $-$8.31 & $-$0.5 & +13.83 & $-$7.67 & +6.2 & +5.88 & $-$2.65 & +17.8 \\
\rowcolor[gray]{0.94}\multicolumn{17}{@{}l}{\budgetmodelicon{qwen} \textbf{Qwen3.8-Flash}} \\
& No thinking & 21.52 & 40.99 & 0.0 & 3.39 & 34.32 & 0.0 & 32.08 & 45.58 & 0.0 & 25.53 & 43.67 & 0.0 & 29.41 & 35.12 & 0.0 \\
& 4k & 30.49 & 21.88 & 26.7 & 18.64 & 8.64 & 11.6 & 37.74 & 27.55 & 19.5 & 34.04 & 28.63 & 42.9 & 29.41 & 13.47 & 11.7 \\
& 8k & 40.36 & 27.31 & 43.5 & 22.03 & 18.31 & 22.3 & 50.94 & 27.67 & 32.2 & 45.74 & 33.29 & 65.5 & \textbf{41.18} & 24.50 & 27.7 \\
& 16k & 41.70 & 27.15 & 44.0 & \textbf{37.29} & 16.47 & 21.9 & 54.72 & 27.60 & 30.9 & 37.23 & 34.36 & 68.6 & \textbf{41.18} & 23.29 & 23.2 \\
& 256k & \textbf{44.39} & 28.11 & 51.7 & 27.12 & 23.20 & 42.3 & \textbf{56.60} & 27.16 & 33.3 & \textbf{48.94} & 33.27 & 71.4 & \textbf{41.18} & 19.71 & 29.3 \\
& $\Delta_{\text{4k}\to\text{256k}}$ & +13.90 & +6.24 & +24.9 & +8.47 & +14.56 & +30.7 & +18.87 & $-$0.39 & +13.8 & +14.89 & +4.64 & +28.5 & +11.76 & +6.24 & +17.6 \\
\rowcolor[gray]{0.94}\multicolumn{17}{@{}l}{\budgetmodelicon{minimax} \textbf{MiniMax-M3.1-Flash}} \\
& Low & 32.29 & 32.57 & 34.6 & 10.17 & 26.69 & 21.4 & 43.40 & 31.75 & 28.0 & 41.49 & 37.02 & 48.3 & 23.53 & 31.94 & 28.4 \\
& Medium & 31.84 & 36.19 & 48.2 & 13.56 & 36.41 & 36.6 & 52.83 & 31.63 & 35.9 & 31.91 & 38.91 & 62.3 & 29.41 & 35.18 & 53.2 \\
& High & 35.87 & 35.84 & 55.6 & 10.17 & 39.64 & 55.0 & 47.17 & 31.39 & 37.0 & 45.74 & 36.69 & 69.5 & \textbf{35.29} & 31.18 & 41.7 \\
& Extra High & \textbf{38.57} & 35.41 & 62.9 & \textbf{15.25} & 39.39 & 57.6 & 54.72 & 32.64 & 46.1 & 44.68 & 34.34 & 76.2 & \textbf{35.29} & 34.71 & 59.6 \\
& Max & \textbf{38.57} & 35.25 & 65.7 & 10.17 & 41.12 & 63.3 & \textbf{58.49} & 29.79 & 43.9 & \textbf{46.81} & 34.18 & 80.3 & 29.41 & 35.53 & 59.1 \\
& $\Delta_{\text{Low}\to\text{Max}}$ & +6.28 & +2.68 & +31.1 & +0.00 & +14.42 & +42.0 & +15.09 & $-$1.97 & +15.9 & +5.32 & $-$2.84 & +32.0 & +5.88 & +3.59 & +30.7 \\
\rowcolor[gray]{0.94}\multicolumn{17}{@{}l}{\budgetmodelicon{claude} \textbf{Claude-Opus-5.5}} \\
& Low & 33.18 & 6.82 & 1.2 & 20.34 & 1.47 & 0.3 & 33.96 & 6.62 & 0.9 & 42.55 & 9.88 & 2.0 & 23.53 & 9.00 & 0.9 \\
& Medium & 46.19 & 16.12 & 4.2 & 25.42 & 6.78 & 1.4 & 50.94 & 17.11 & 3.3 & 56.38 & 20.90 & 6.5 & 47.06 & 19.00 & 4.1 \\
& Max & \textbf{62.78} & 32.67 & 44.4 & \textbf{52.54} & 32.80 & 37.0 & \textbf{66.04} & 33.51 & 41.4 & \textbf{67.02} & 31.34 & 52.9 & \textbf{64.71} & 36.82 & 33.8 \\
& $\Delta_{\text{Low}\to\text{Max}}$ & +29.60 & +25.85 & +43.2 & +32.20 & +31.32 & +36.8 & +32.08 & +26.89 & +40.6 & +24.47 & +21.45 & +50.9 & +41.18 & +27.82 & +32.9 \\
\bottomrule
\end{tabular*}
\end{table*}

%% file: sections/06_conclusion.tex
\section{Conclusion}
\label{sec:conclusion}

CruxSearch evaluates \emph{Reasoning-in-the-Loop} multimodal search on 223 expert-verified tasks in which intermediate inferences guide evidence retrieval and use.
All five model sweeps yield net accuracy gains overall and in Reduction and Clue Unification.
Trajectory analysis associates resolved cruxes with higher accuracy in Qwen3.8-Max and Claude-Opus-5.5; both inspect evidence more often at higher settings.
CruxSearch links end-to-end evaluation to the intermediate judgments that guide multimodal search.
The four task families connect visual verification, candidate elimination, clue linking, and spatial correspondence to concrete search decisions.
Budget analysis further characterizes how agents allocate reasoning and tool use to these evidence operations.

%% file: sections/07_llm_usage.tex
\section*{LLM Usage Statement}
LLMs were used for task construction, validation, and trajectory annotation. ChatGPT was used to assist with language polishing of the manuscript.\par

%% file: sections/90_supplementary.tex
\begingroup
\newcommand{\suppmodelicon}[1]{\makebox[1.2em][c]{\raisebox{-0.12em}{\includegraphics[width=0.9em,height=0.9em,keepaspectratio]{fig/model_icons/#1.pdf}}}\hspace{0.2em}}
\newcolumntype{Z}{>{\columncolor[RGB]{234,243,250}[\tabcolsep][0pt]}r}
\raggedbottom
\renewcommand{\paragraph}[1]{\par\addvspace{5pt}\noindent\textbf{#1}\enspace\ignorespaces}
\captionsetup{skip=3pt}
\setlength{\textfloatsep}{6pt plus 2pt minus 2pt}
\setlength{\floatsep}{5pt plus 2pt minus 2pt}
\setlength{\intextsep}{6pt plus 2pt minus 2pt}
\setlength{\dbltextfloatsep}{6pt plus 2pt minus 2pt}
\setlength{\dblfloatsep}{5pt plus 2pt minus 2pt}
\renewenvironment{table}[1][]{\par\addvspace{6pt}\noindent\begin{minipage}{\linewidth}\captionsetup{type=table,width=\linewidth}}{\end{minipage}\par\addvspace{6pt}}
\renewenvironment{figure}[1][]{\par\addvspace{6pt}\noindent\begin{minipage}{\linewidth}\captionsetup{type=figure,width=\linewidth}}{\end{minipage}\par\addvspace{6pt}}
\onecolumn
\begin{center}
\Large\textbf{\thetitle}\\[0.5em]
Supplementary Material
\end{center}
\begingroup
\ifdefined\nolinenumbers\nolinenumbers\fi
\hypersetup{linktoc=all,linkcolor=black}
\setcounter{tocdepth}{3}
\ifdefined\cvprnonanonymous
  \setcounter{tocdepth}{-1}
  \addtocontents{toc}{\protect\setcounter{tocdepth}{3}}
\fi
\makeatletter
\def\numberline#1\hskip -1em.~{\hb@xt@\@tempdima{#1.\hfil}}
\makeatother
\tableofcontents
\endgroup
\twocolumn
\appendix
\setcounter{dbltopnumber}{3}

\input{sections/94_supp_protocol}

\section{Detailed Accuracy Results}
\label{sec:supp-budget}

\subsection{Cross-Benchmark Budget Results}
GPT-6.1-sol improves at every step on CruxSearch and peaks at Extra High on BrowseComp-V3 (\cref{tab:supp-cross-bench}).
Qwen3.8-Max peaks at 8k on VisBrowse, 16k on CruxSearch and MMSearch-Plus, and 256k on BrowseComp-V3.

\begin{table*}[!t]
\input{tables/cross_bench_effort}
\end{table*}

\subsection{Paired Answer Outcomes}
\label{sec:supp-paired-outcomes}
Across tasks judged at both settings, the higher setting turns 41, 75, and 50 answers from incorrect to correct for GPT-6.1-sol (Low to Max), Claude-Opus-5.5 (Low to Max), and Qwen3.8-Max (4k to 256k), with 12, 9, and 16 reversals, respectively (\cref{fig:supp-paired}).
On Correction, Claude-Opus-5.5 records 20 such transitions across 59 paired tasks with one reversal, and Qwen3.8-Max records 10 with four reversals.
On Reduction, Qwen3.8-Max records 17 such transitions across 47 paired tasks with four reversals.

\begin{figure*}[!t]
\centering
\includegraphics[width=0.85\textwidth]{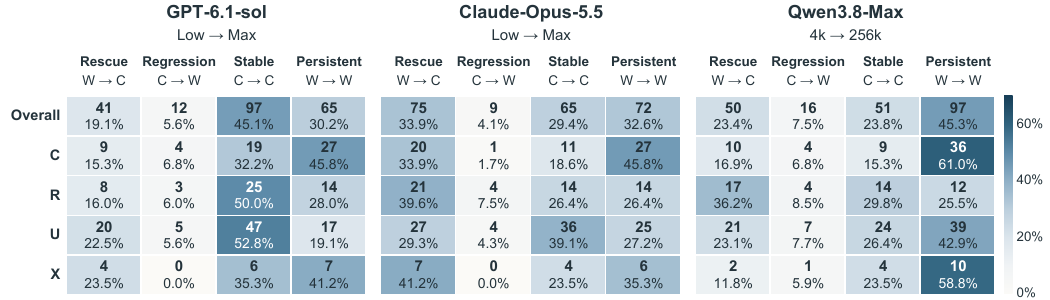}
\caption{\textbf{Paired answer outcomes across reasoning settings.} Each cell gives a count and its share of tasks in the row with judgments at both settings. Rows C, R, U, and X are task families. Column labels use W and C for incorrect and correct answers.}
\label{fig:supp-paired}
\end{figure*}

\subsection{Domain Results}
\label{sec:supp-domain}
\begin{table*}[!t]
\input{tables/supplement/domain_accuracy}
\end{table*}

Claude-Opus-5.5 (62.8\% overall) leads Society \& Public Affairs (68.3\%) and Technology \& Engineering (72.7\%). GPT-6.1-sol (61.9\% overall) leads Science \& Academia (68.4\%) and Arts \& Music (62.1\%).
GPT-6-sol leads Media \& Games (78.8\%), and GPT-5.6-sol leads Medicine \& Biology (78.6\%). Sports has the lowest best-model accuracy (47.6\%), with Claude-Opus-5.5, GPT-6-sol, and Kimi-k3 each solving 10 of 21 tasks (\cref{tab:domain-groups,tab:supp-domain}).

\section{Computation and Search Behavior}
\label{sec:supp-cost}

\subsection{API Cost and Accuracy}
For GPT-6.1-sol, accuracy rises from 49.33\% at Low (\$0.165 per task) to 61.43\% at Extra High (\$0.432). Max adds 0.45 percentage points at \$0.595 per task, a 38\% increase in cost over Extra High (\cref{tab:supp-cross-bench,fig:supp-cost-budget}).
At Max, Claude-Opus-5.5 exceeds GPT-6.1-sol by 0.90 accuracy points at about ten times the mean API cost per task (\cref{tab:supp-cost}).
Qwen3.8-Max's mean API cost falls from 4k to 16k, reaching \$0.80 per task (\cref{fig:supp-cost-budget,tab:supp-cost}).
Among the configurations in \cref{tab:supp-cost}, Qwen3.8-Flash (16k) has the lowest mean API cost (\$0.08 per task) and reaches 41.70\% accuracy.
\begin{figure*}[!t]
\centering
\includegraphics[width=\textwidth,height=0.542\textwidth]{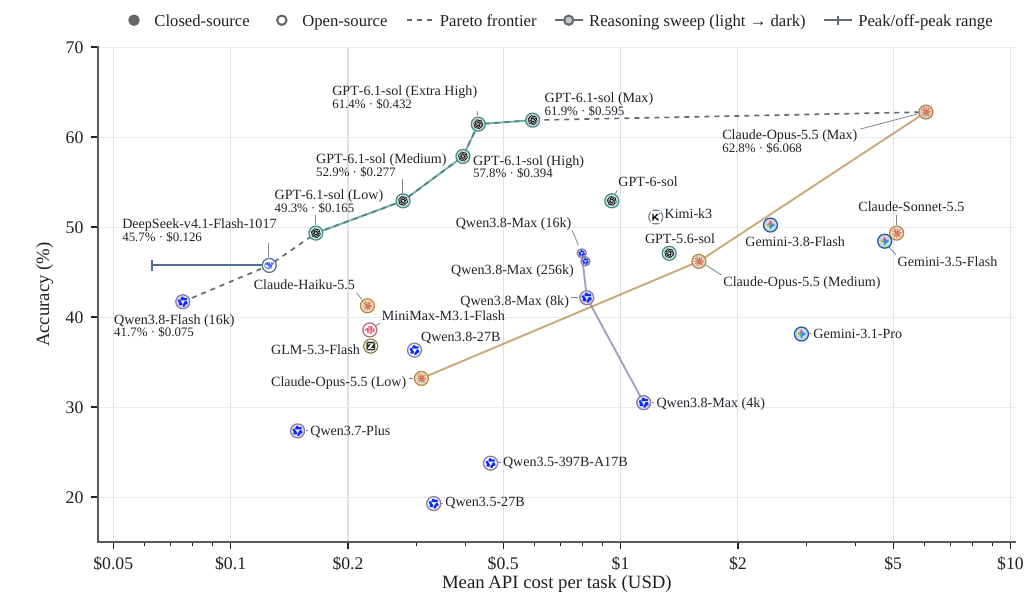}
\caption{\textbf{API cost and accuracy on CruxSearch.} Points show evaluated model configurations and reasoning settings, with mean API cost per task on a logarithmic scale. The dashed line marks the Pareto frontier.}
\label{fig:supp-cost-budget}
\end{figure*}
\input{tables/supplement/cost_efficiency}

\input{sections/95_reasoning_token_distribution}

\input{sections/96.different_bench_tool}

\input{sections/97.Temporal_Organization_of_Multimodal_Evidence}

\section{Crux Resolution and Visual Reasoning}
\label{sec:supp-reasoning-attribution}

\subsection{Crux Resolution Protocol}
\label{sec:supp-crux-protocol}
For Clue Unification and Reduction, crux resolution measures whether the agent identifies the intermediate entity specified during task construction. Qwen3.8-Max annotates each trajectory using a family-specific prompt (\cref{fig:supp-crux-judge-prompt}).

\paragraph{Clue Unification.}
A trajectory resolves the crux when a statement or search query names the hidden hub that links the clues. An alias, abbreviation, translation, or uniquely identifying description also counts.
The hub name suffices even when the agent omits a qualifier that follows a dash in the reference name or appears in the shared attribute. Naming only people, organizations, or places along the branches leaves the hub unresolved.
When the reference specifies the entity at the end of each branch, the judge also records which of those entities the agent mentions by name, alias, or a uniquely identifying detail.

\paragraph{Reduction.}
The crux is resolved when the agent singles out the sole candidate satisfying all constraints, by naming it, using an alias or translation, or searching for its details after choosing it.
Listing the target among several possibilities leaves the choice open. The judge also records which candidate, if any, the agent chooses before answering.

\paragraph{Trajectory evidence.}
The judge compares the question, reference, and final answer with the agent's statements and tool-call arguments in chronological order, excluding tool responses and private reasoning.
When the agent identifies the hidden hub or singles out the surviving candidate, the judge records the first such turn and quotes the shortest supporting passage.

\subsection{Crux Resolution and Answer Accuracy}
Trajectories that resolve the crux reach higher answer accuracy than unresolved trajectories for both Qwen3.8-Max at 16k and Claude-Opus-5.5 at Max (\cref{tab:supp-crux-comparison}).
Both models are evaluated on the same 100 randomly sampled Clue Unification and Reduction tasks, annotated under \cref{sec:supp-crux-protocol}.
\input{tables/supplement/crux_comparison}

\subsection{Evidence Acquisition and Visual Inference}
\label{sec:supp-visual-mechanisms}
Mechanism A is reasoning to acquire visual evidence, such as choosing a crop, a reference image, or a new viewpoint.
Mechanism B is reasoning over visual observations, such as comparing candidates, disambiguating entities, or interpreting spatial clues.
Of the 41 GPT-6.1-sol tasks that change from incorrect at Low to correct at Max (\cref{fig:supp-paired}), 39 involve at least one of these mechanisms.
We label each change A-dominant or B-dominant when the paired comparison attributes it to one mechanism and A+B when both mechanisms contribute.

A-dominant changes are the most common, with 23 tasks, followed by nine B-dominant and seven A+B tasks (\cref{tab:supp-reasoning-attribution}).
Eight of the nine Correction tasks are A-dominant and one is A+B.
Among the 18 Clue Unification tasks, five are B-dominant and four are A+B.

\input{tables/supplement/reasoning_attribution}

\input{sections/98.Case_Study}

\section{Failure Mode Analysis}
\input{sections/92_failure_classification_prompt}

\subsection{Correction Diagnostics}
Using the Correction diagnostic prompt (\cref{fig:supp-crux-judge-prompt}), the judge separately assesses whether the final answer reports an edit, locates the edited element, and recovers its original content.
It also counts web searches for independent records and searches for images of the same subject.

\onecolumn
\section{Agent and Judge Prompts}
\label{sec:supp-prompts}
\input{sections/91_system_prompt}
\clearpage
\input{sections/98_judge_prompt}
\clearpage
\input{sections/99_crux_judge_prompt}
\clearpage
\input{sections/92_failure_prompt_figure}
\clearpage
\endgroup

%% file: sections/94_supp_protocol.tex
\section{Dataset Composition}
\label{sec:supplementary-task-coverage}

CruxSearch contains 223 tasks across four task families and eight domain groups.
Its 21 source labels map to these eight domain groups (\cref{tab:domain-groups}).
All 31 text-only tasks belong to Reduction, and all 94 tasks with two input images belong to Clue Unification (\cref{tab:supp-inputs}).

\input{tables/supplement/dataset_composition}

\section{Agent Interface and Answer Scoring}
\label{sec:supp-protocol}

\subsection{Tool Inputs and Execution Settings}
The agent's system and user prompts appear in \cref{fig:supp-agent-prompt}, with tool definitions in \cref{tab:supp-agent-tools} and execution settings in \cref{tab:supp-agent-protocol}.
\begin{table}
\centering\footnotesize
\caption{Agent tool definitions.}
\label{tab:supp-agent-tools}
\setlength{\tabcolsep}{3pt}
\begin{tabularx}{\linewidth}{@{}>{\raggedright\arraybackslash}p{.45\linewidth}>{\raggedright\arraybackslash}X@{}}
\toprule
Tool & Arguments \\
\midrule
Web search &
  \texttt{queries} (list of text queries), \texttt{k} (maximum result count) \\
\addlinespace[2pt]
Webpage fetch and summarization &
  \texttt{urls} (list of source URLs), \texttt{goal} (information to recover) \\
\addlinespace[2pt]
Text-to-image search &
  \texttt{queries} (list of text queries) \\
\addlinespace[2pt]
Reverse image search &
  \texttt{image\_indexs} (list of input or retrieved image indices) \\
\addlinespace[2pt]
Image cropping &
  \texttt{image\_index} (source image), \texttt{bbox} (normalized $[x_{\min},y_{\min},x_{\max},y_{\max}]$), \texttt{label} (region label or \texttt{null}) \\
\bottomrule
\end{tabularx}
\end{table}

\input{tables/supplement/agent_protocol}

\paragraph{Recorded outputs.}
For each task, we record the extracted and reference answers, answer correctness, interaction turns, token use, and the number of calls to each tool.

\subsection{Answer Scoring}
DeepSeek-v4.1-Flash judges extracted final answers using the prompt in \cref{fig:supp-judge-prompt}. An answer is correct when it matches any accepted reference answer, with differences in case, punctuation, whitespace, formatting, or parenthetical clarification counted as matches. For Correction, all four requested components must match. The judge also records the reported confidence, using 100\% when none is given.

%% file: tables/supplement/dataset_composition.tex
\begin{table}[!ht]
\centering\footnotesize
\caption{Source labels and task counts by domain group.}
\label{tab:domain-groups}
\setlength{\tabcolsep}{3pt}
\renewcommand{\arraystretch}{1.02}
\begin{tabularx}{\columnwidth}{@{}l>{\raggedright\arraybackslash}Xr@{}}
\toprule
Domain group & Source labels & Tasks \\
\midrule
Society \& Public Affairs & Society, Military, Politics, Law, Business & 41 \\
Science \& Academia & Astronomy, Chemistry, Academics, Math, Physics & 38 \\
Technology \& Engineering & Technology, Computer Science, Engineering & 33 \\
Media \& Games & Media, Games & 33 \\
Arts \& Music & Art, Music & 29 \\
Sports & Sports & 21 \\
Medicine \& Biology & Medicine, Biology & 14 \\
Geography & Geography & 14 \\
\midrule
Total & & 223 \\
\bottomrule
\end{tabularx}
\end{table}

\begin{table}[!ht]
\centering\footnotesize
\caption{Task counts by family and number of input images.}
\label{tab:supp-inputs}
\setlength{\tabcolsep}{3pt}
\renewcommand{\arraystretch}{1.02}
\begin{tabular*}{\linewidth}{@{\extracolsep{\fill}}lrrrr@{}}
\toprule
Family & 0 & 1 & 2 & Total \\
\midrule
Correction & 0 & 59 & 0 & 59 \\
Reduction & 31 & 22 & 0 & 53 \\
Clue Unification & 0 & 0 & 94 & 94 \\
X-View Closure & 0 & 17 & 0 & 17 \\
\midrule
Total & 31 & 98 & 94 & 223 \\
\bottomrule
\end{tabular*}
\end{table}

%% file: tables/supplement/agent_protocol.tex
\begin{table}[!ht]
\centering\footnotesize
\caption{Task counts and shared execution settings for the cross-benchmark budget comparisons. All runs use the CruxSearch tool interface.}
\label{tab:supp-agent-protocol}
\setlength{\tabcolsep}{3pt}
\renewcommand{\arraystretch}{1.02}
\begin{tabularx}{\columnwidth}{@{}p{0.34\columnwidth}X@{}}
\toprule
Benchmark & Tasks \\
\midrule
CruxSearch & 223 \\
MMSearch-Plus & 311 \\
BrowseComp-V3 & 300 \\
VisBrowse-Bench & 169 \\
\midrule
Setting & Value \\
\midrule
Turn limit & 50 \\
Tool-result images & At most ten \\
Image resizing & Long side at most 1,024 pixels \\
Context limit & 262,144 tokens \\
Execution retries & Up to three \\
\bottomrule
\end{tabularx}
\end{table}

%% file: tables/cross_bench_effort.tex
\begingroup
\centering\fontsize{8}{9.6}\selectfont
\captionsetup{width=\linewidth}
\caption{Accuracy (\%) by reasoning setting. Qwen budgets are tokens per response. MMS+, BC-V3, and VB denote MMSearch-Plus, BrowseComp-V3, and VisBrowse-Bench, respectively. Crux denotes CruxSearch.}
\label{tab:supp-cross-bench}
\setlength{\tabcolsep}{1.2pt}
\renewcommand{\arraystretch}{0.96}
\noindent
\begin{minipage}[t]{0.32\linewidth}
\begin{tabular*}{\linewidth}{@{\extracolsep{\fill}}lArrr@{}}
\toprule
\multicolumn{5}{c}{\suppmodelicon{openai} \textbf{GPT-6.1-sol}} \\
\midrule
\textbf{Setting} & \textbf{Crux} & \textbf{MMS+} & \textbf{BC-V3} & \textbf{VB} \\
\midrule
Low & 49.33 & 68.17 & 61.00 & 71.60 \\
Medium & 52.91 & 71.70 & 65.33 & 72.19 \\
High & 57.85 & 76.85 & 67.33 & 74.56 \\
Extra High & 61.43 & 76.21 & \textbf{68.33} & 75.74 \\
Max & \textbf{61.88} & \textbf{78.14} & 67.00 & \textbf{77.51} \\
\bottomrule
\end{tabular*}
\end{minipage}\hfill
\begin{minipage}[t]{0.32\linewidth}
\begin{tabular*}{\linewidth}{@{\extracolsep{\fill}}lArrr@{}}
\toprule
\multicolumn{5}{c}{\suppmodelicon{qwen} \textbf{Qwen3.8-Max}} \\
\midrule
\textbf{Setting} & \textbf{Crux} & \textbf{MMS+} & \textbf{BC-V3} & \textbf{VB} \\
\midrule
No thinking & 23.32 & 49.52 & 45.00 & 57.99 \\
4k & 30.49 & 58.52 & 58.67 & 71.60 \\
8k & 42.15 & 62.38 & 59.33 & \textbf{72.78} \\
16k & \textbf{47.09} & \textbf{62.70} & 60.00 & 71.01 \\
256k & 46.19 & 58.84 & \textbf{61.67} & 70.41 \\
\bottomrule
\end{tabular*}
\end{minipage}\hfill
\begin{minipage}[t]{0.32\linewidth}
\begin{tabular*}{\linewidth}{@{\extracolsep{\fill}}lArrr@{}}
\toprule
\multicolumn{5}{c}{\suppmodelicon{qwen} \textbf{Qwen3.8-Flash}} \\
\midrule
\textbf{Setting} & \textbf{Crux} & \textbf{MMS+} & \textbf{BC-V3} & \textbf{VB} \\
\midrule
No thinking & 21.52 & 38.26 & 37.67 & 55.62 \\
4k & 30.49 & 44.69 & 48.33 & 69.23 \\
8k & 40.36 & 56.27 & 52.33 & 67.46 \\
16k & 41.70 & 54.34 & 52.33 & \textbf{72.78} \\
256k & \textbf{44.39} & \textbf{59.49} & \textbf{53.67} & 67.46 \\
\bottomrule
\end{tabular*}
\end{minipage}
\par\endgroup

%% file: tables/supplement/domain_accuracy.tex
\begingroup
\centering\footnotesize
\captionsetup{width=\linewidth}
\caption{CruxSearch accuracy (\%) by domain.}
\label{tab:supp-domain}
\setlength{\tabcolsep}{3pt}
\renewcommand{\arraystretch}{1.05}
\begin{tabular*}{\linewidth}{@{\extracolsep{\fill}}lArrrrrrrr@{}}
\toprule
Model & All & Soc. & Sci. & Tech. & Media & Arts & Sports & Geo. & Med. \\
\midrule
\suppmodelicon{claude} Claude-Opus-5.5 & \textbf{62.8} & \textbf{68.3} & 60.5 & \textbf{72.7} & 75.8 & 51.7 & \textbf{47.6} & 50.0 & 57.1 \\
\suppmodelicon{openai} GPT-6.1-sol & 61.9 & 63.4 & \textbf{68.4} & 66.7 & 66.7 & \textbf{62.1} & 38.1 & \textbf{57.1} & 57.1 \\
\suppmodelicon{openai} GPT-6-sol & 52.9 & 41.5 & 55.3 & 51.5 & \textbf{78.8} & 48.3 & \textbf{47.6} & 42.9 & 50.0 \\
\suppmodelicon{openai} GPT-5.6-sol & 47.1 & 41.5 & 52.6 & 42.4 & 63.6 & 27.6 & 42.9 & 35.7 & \textbf{78.6} \\
\suppmodelicon{qwen} Qwen3.8-Max & 47.1 & 31.7 & 47.4 & 57.6 & 69.7 & 41.4 & 28.6 & 42.9 & 57.1 \\
\suppmodelicon{qwen} Qwen3.8-Flash & 41.7 & 36.6 & 44.7 & 54.5 & 45.5 & 37.9 & 42.9 & 35.7 & 21.4 \\
\suppmodelicon{qwen} Qwen3.7-Plus & 27.4 & 14.6 & 39.5 & 27.3 & 45.5 & 20.7 & 33.3 & 7.1 & 14.3 \\
\suppmodelicon{kimi} Kimi-k3 & 51.1 & 39.0 & 44.7 & 66.7 & 63.6 & 48.3 & \textbf{47.6} & 28.6 & 71.4 \\
\suppmodelicon{minimax} MiniMax-M3.1-Flash & 38.6 & 26.8 & 44.7 & 51.5 & 57.6 & 31.0 & 19.0 & 14.3 & 50.0 \\
\suppmodelicon{zai} GLM-5.3-Flash & 36.8 & 29.3 & 47.4 & 24.2 & 63.6 & 27.6 & 28.6 & 7.1 & 57.1 \\
\suppmodelicon{qwen} Qwen3.8-27B & 36.3 & 34.1 & 34.2 & 30.3 & 60.6 & 34.5 & 23.8 & 14.3 & 50.0 \\
\suppmodelicon{qwen} Qwen3.5-27B & 19.3 & 19.5 & 31.6 & 15.2 & 21.2 & 6.9 & 23.8 & 7.1 & 21.4 \\
\bottomrule
\end{tabular*}
\endgroup

%% file: tables/supplement/cost_efficiency.tex
\begin{table}[!ht]
\centering\fontsize{7}{8.4}\selectfont
\captionsetup{width=\columnwidth}
\caption{API cost at public rates. \$/correct divides mean cost per task by the fraction correct.}
\label{tab:supp-cost}
\setlength{\tabcolsep}{2pt}
\renewcommand{\arraystretch}{0.95}
\begin{tabular*}{\linewidth}{@{\extracolsep{\fill}}lArrrr@{}}
\toprule
Model & Acc & \$/task & \$/correct & Prompt (M) & Comp. (K) \\
\midrule
\suppmodelicon{claude} Claude-Opus-5.5 & \textbf{62.78} & 6.07 & 9.67 & 3.02 & 56.8 \\
\suppmodelicon{openai} GPT-6.1-sol & 61.88 & 0.60 & 0.96 & 1.48 & 15.7 \\
\suppmodelicon{openai} GPT-6-sol & 52.91 & 0.95 & 1.79 & 1.25 & 5.9 \\
\suppmodelicon{gemini} Gemini-3.8-Flash & 50.22 & 2.42 & 4.82 & 3.18 & 16.9 \\
\suppmodelicon{claude} Claude-Sonnet-5.5 & 49.33 & 5.10 & 10.35 & 4.67 & 170.1 \\
\suppmodelicon{gemini} Gemini-3.5-Flash & 48.43 & 4.76 & 9.82 & 3.10 & 16.6 \\
\suppmodelicon{openai} GPT-5.6-sol & 47.09 & 1.33 & 2.83 & 0.95 & 10.4 \\
\suppmodelicon{qwen} Qwen3.8-Max (16k) & 47.09 & 0.80 & 1.69 & 1.35 & 46.4 \\
\suppmodelicon{qwen} Qwen3.8-Flash (16k) & 41.70 & 0.08 & 0.18 & 1.95 & 47.6 \\
\suppmodelicon{claude} Claude-Haiku-5.5 & 41.26 & 0.22 & 0.54 & 2.20 & 177.3 \\
\suppmodelicon{gemini} Gemini-3.1-Pro & 38.12 & 2.91 & 7.63 & 1.83 & 22.4 \\
\suppmodelicon{qwen} Qwen3.7-Plus & 27.35 & 0.15 & 0.54 & 0.88 & 12.8 \\
\addlinespace[2pt]
\suppmodelicon{kimi} Kimi-k3 & 51.12 & 1.23 & 2.41 & 1.61 & 30.1 \\
\suppmodelicon{deepseek} DeepSeek-v4.1-Flash-1017 & 45.74 & 0.13 & 0.27 & 3.50 & 44.5 \\
\suppmodelicon{minimax} MiniMax-M3.1-Flash & 38.57 & 0.23 & 0.59 & 2.92 & 73.2 \\
\suppmodelicon{zai} GLM-5.3-Flash & 36.77 & 0.23 & 0.62 & 2.80 & 74.1 \\
\suppmodelicon{qwen} Qwen3.8-27B & 36.32 & 0.30 & 0.82 & 0.91 & 29.2 \\
\suppmodelicon{qwen} Qwen3.5-397B-A17B & 23.77 & 0.46 & 1.95 & 0.71 & 10.0 \\
\suppmodelicon{qwen} Qwen3.5-27B & 19.28 & 0.33 & 1.72 & 1.04 & 7.9 \\
\bottomrule
\end{tabular*}
\end{table}

%% file: sections/95_reasoning_token_distribution.tex
\subsection{Interaction Counts and Token Use}
\label{sec:supp-budget-turns}
\label{sec:supp-tokens}
At a 256k reasoning budget, Qwen3.8-Max averages 18.5 turns per CruxSearch trajectory (\cref{tab:tool-usage-highest-effort}).

\begin{figure}
\centering
\includegraphics[width=\linewidth]{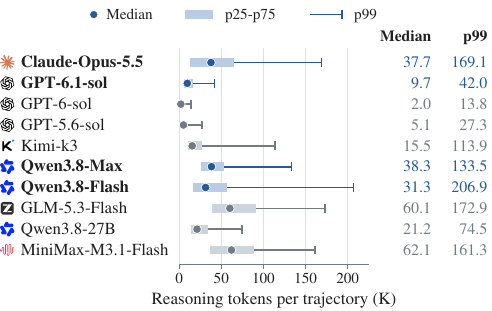}
\caption{\textbf{Reasoning tokens per trajectory.} Points mark medians, thick segments span the 25th--75th percentiles, and whiskers extend to the 99th percentile.}
\label{fig:supp-trajectory-summary}
\end{figure}
Qwen3.8-Flash uses fewer reasoning tokens than Qwen3.8-Max at the median, 31.3K versus 38.3K, but more at the 99th percentile, 206.9K versus 133.5K (\cref{fig:supp-trajectory-summary}).

\subsection{Reasoning Token Use Across Benchmarks}
\label{sec:supp-reasoning-tokens}
\begin{figure*}[!t]
\centering
\includegraphics[width=\textwidth]{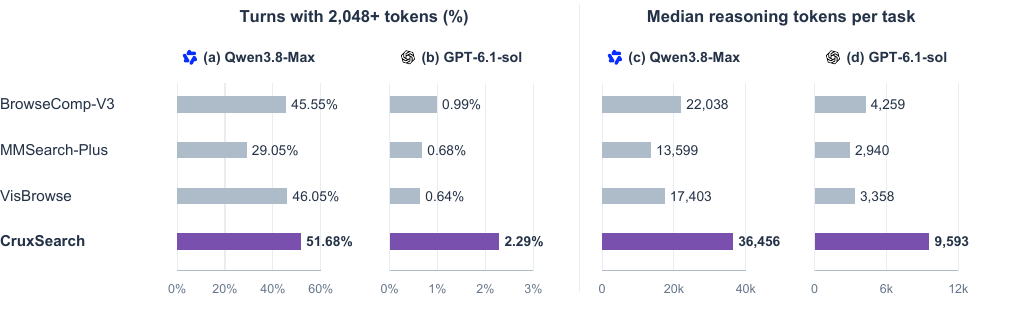}
\caption{\textbf{Per-turn reasoning frequency and total reasoning tokens per task.}
(a, b) Task-equal share of turns with at least 2,048 reasoning tokens. Each bar averages the within-task shares. (c, d) Median task-level sum of recorded per-turn reasoning tokens.}
\label{fig:reasoning-comparison}
\end{figure*}

Cross-benchmark totals sum the reasoning tokens recorded at each turn, whereas the trajectory distribution in \cref{fig:supp-trajectory-summary} uses API-level token records.
\begin{table}
\caption{Share of turns reaching each reasoning-token threshold (\%). Task-equal weighting averages within-task shares. All-turn weighting pools recorded turns.}
\label{tab:reasoning-turn-thresholds}
\input{tables/supplement/reasoning_turn_thresholds}
\end{table}

\paragraph{Total reasoning use.}
On CruxSearch, the median task total is 1.65--2.68 times the other benchmarks' medians for Qwen3.8-Max and 2.25--3.26 times for GPT-6.1-sol (\cref{fig:reasoning-comparison}c,d).

\paragraph{Threshold frequencies.}
With tasks weighted equally, CruxSearch has the highest share of turns reaching each of the two reasoning-token thresholds in \cref{tab:reasoning-turn-thresholds} (1,024 and 2,048) for both models.
At 2,048 tokens, the CruxSearch shares are 51.68\% for Qwen3.8-Max and 2.29\% for GPT-6.1-sol (\cref{fig:reasoning-comparison}a,b), exceeding the other benchmarks by 5.63--22.63 and 1.30--1.65 percentage points, respectively.

%% file: tables/supplement/reasoning_turn_thresholds.tex
\begingroup
\centering\fontsize{7.2}{8.6}\selectfont
\setlength{\tabcolsep}{2.5pt}
\renewcommand{\arraystretch}{1.04}
\begin{tabular*}{\linewidth}{@{\extracolsep{\fill}}lrArZ@{}}
\toprule
& \multicolumn{2}{c}{$\geq 1{,}024$ tokens} & \multicolumn{2}{c}{$\geq 2{,}048$ tokens} \\
\cmidrule(lr){2-3}\cmidrule(l){4-5}
Benchmark & All-turn & Task-equal & All-turn & Task-equal \\
\midrule
\multicolumn{5}{@{}l}{\suppmodelicon{qwen} \textbf{Qwen3.8-Max}} \\
BrowseComp-V3 & 67.60 & 71.12 & 39.31 & 45.55 \\
MMSearch-Plus & 55.12 & 52.87 & 28.87 & 29.05 \\
VisBrowse & 71.01 & 72.33 & 43.71 & 46.05 \\
\textbf{CruxSearch} & \textbf{74.30} & \textbf{79.45} & \textbf{43.88} & \textbf{51.68} \\
\midrule
\multicolumn{5}{@{}l}{\suppmodelicon{openai} \textbf{GPT-6.1-sol}} \\
BrowseComp-V3 & \textbf{17.28} & 15.63 & 1.99 & 0.99 \\
MMSearch-Plus & 13.62 & 8.94 & 1.82 & 0.68 \\
VisBrowse & 12.46 & 12.04 & 0.93 & 0.64 \\
\textbf{CruxSearch} & 17.23 & \textbf{17.30} & \textbf{2.55} & \textbf{2.29} \\
\bottomrule
\end{tabular*}
\endgroup

%% file: sections/96.different_bench_tool.tex
\subsection{Tool Use Across Benchmarks}
Both models average the most tool calls per recorded trajectory on CruxSearch,
with 27.7 for Qwen3.8-Max and 37.5 for GPT-6.1-sol
(\cref{tab:tool-usage-highest-effort}).
CruxSearch also has the highest per-trajectory count of image crops for
Qwen3.8-Max (6.0) and of text-to-image searches for GPT-6.1-sol (8.9).

\begin{table}
\centering
\fontsize{8}{9.6}\selectfont
\captionsetup{width=\linewidth}
\caption{Mean turns and tool calls per recorded trajectory for
Qwen3.8-Max (262,144-token reasoning budget) and GPT-6.1-sol (Max effort).
Qwen3.8-Max totals include standalone page fetches.
MMS+, BC-V3, and VB denote MMSearch-Plus, BrowseComp-V3, and VisBrowse-Bench.}
\label{tab:tool-usage-highest-effort}

\setlength{\tabcolsep}{2pt}
\renewcommand{\arraystretch}{1.0}
\begin{tabular*}{\linewidth}{@{\extracolsep{\fill}}lccc>{\bfseries}c@{}}
\toprule
\textbf{Metric} & \textbf{MMS+} & \textbf{BC-V3} & \textbf{VB} & CruxSearch \\
\midrule
\multicolumn{5}{@{}l}{\suppmodelicon{qwen}\textbf{Qwen3.8-Max}} \\
Turns & 10.3 & 12.3 & 9.6 & 18.5 \\
Web search & 5.0 & 5.8 & 4.2 & 9.0 \\
Webpage fetch and summarization & 3.6 & 6.0 & 3.8 & 6.6 \\
Text-to-image search & 1.2 & 1.5 & 1.9 & 4.5 \\
Reverse image search & 1.6 & 1.4 & 1.2 & 1.6 \\
Image cropping & 2.8 & 2.8 & 3.5 & 6.0 \\
Total calls & 14.1 & 17.4 & 14.6 & 27.7 \\
\midrule
\multicolumn{5}{@{}l}{\suppmodelicon{openai}\textbf{GPT-6.1-sol}} \\
Turns & 10.4 & 10.8 & 7.8 & 19.7 \\
Web search & 6.3 & 6.6 & 4.2 & 13.3 \\
Webpage fetch and summarization & 5.0 & 6.7 & 4.4 & 10.0 \\
Text-to-image search & 2.6 & 2.5 & 2.5 & 8.9 \\
Reverse image search & 1.7 & 1.5 & 1.1 & 2.5 \\
Image cropping & 1.1 & 1.1 & 1.0 & 2.8 \\
Total calls & 16.6 & 18.4 & 13.2 & 37.5 \\
\bottomrule
\end{tabular*}
\end{table}

%% file: sections/97.Temporal_Organization_of_Multimodal_Evidence.tex
\begin{table*}[!t]
  \centering\footnotesize
  \captionsetup{width=\linewidth,justification=raggedright,singlelinecheck=false}
  \caption{Visual call counts and cross-modal switching.
  E/M/L denote the early, middle, and late thirds.
  All-stage coverage is the percentage of trajectories with at least one visual tool call in every third.
  A switch is a change between text and visual tool use across consecutive tool-using turns.
  Switch/Task averages counts per trajectory. Switch/Turn averages each trajectory's switch count divided by all its agent turns, expressed as a percentage.}
  \label{tab:visual-timing}
  \setlength{\tabcolsep}{2.6pt}
  \renewcommand{\arraystretch}{0.98}
  \begin{tabular*}{\textwidth}{@{\extracolsep{\fill}}l l c c c c c@{}}
  \toprule
  \textbf{Benchmark} & \textbf{Model}
    & \textbf{Visual Calls/Task (E/M/L)} & \textbf{Total}
    & \textbf{All-stage coverage}
    & \textbf{Switch/Task} & \textbf{Switch/Turn} \\
  \midrule
  MMSearch-Plus & \suppmodelicon{qwen} Qwen3.8-Max
    & 3.2 / 1.4 / 1.0 & 5.6
    & 34.9\% & 3.9 & 36.3\% \\
  MMSearch-Plus & \suppmodelicon{openai} GPT-6.1-sol
    & 2.5 / 1.7 / 1.2 & 5.3
    & 31.5\% & 5.4 & 41.6\% \\
  \addlinespace[2pt]
  BrowseComp-V3 & \suppmodelicon{qwen} Qwen3.8-Max
    & 2.5 / 1.7 / 1.6 & 5.7
    & 46.0\% & 4.3 & 38.3\% \\
  BrowseComp-V3 & \suppmodelicon{openai} GPT-6.1-sol
    & 2.1 / 1.7 / 1.3 & 5.1
    & 44.8\% & 5.0 & 46.2\% \\
  \addlinespace[2pt]
  VisBrowse & \suppmodelicon{qwen} Qwen3.8-Max
    & 2.8 / 2.1 / 1.8 & 6.6
    & 60.2\% & 4.9 & 52.3\% \\
  VisBrowse & \suppmodelicon{openai} GPT-6.1-sol
    & 1.8 / 1.5 / 1.2 & 4.5
    & 41.6\% & 4.6 & 56.3\% \\
  \addlinespace[2pt]
  \textbf{CruxSearch} & \suppmodelicon{qwen} \textbf{Qwen3.8-Max}
    & \textbf{4.7 / 3.7 / 3.7} & \textbf{12.1}
    & \textbf{83.9\%}
    & \textbf{8.8} & \textbf{50.0\%} \\
  \textbf{CruxSearch} & \suppmodelicon{openai} \textbf{GPT-6.1-sol}
    & \textbf{4.8 / 4.9 / 4.5} & \textbf{14.3}
    & \textbf{90.2\%}
    & \textbf{13.7} & \textbf{69.5\%} \\
  \bottomrule
  \end{tabular*}
\end{table*}

\subsection{Tool Use Across Trajectory Stages}
\label{sec:temporal-tool-use}

\subsubsection{Visual Tool Coverage by Stage}

For each recorded trajectory, let $T$ be the total number of agent
turns and $t$ the turn containing a tool call. We normalize its position as
$(t-1)/(T-1)$ and divide the trajectory into early, middle, and late
thirds. Visual tools include reverse-image search, text-to-image search, and
image cropping. Text tools include web search, webpage fetch and
summarization, and occasional standalone page fetches. We measure the
number of visual calls, the share of trajectories with a visual call in each stage,
and how often agents switch between text and visual tools
(\cref{tab:visual-timing}).

\begin{figure}
  \centering
  \includegraphics[width=\linewidth]{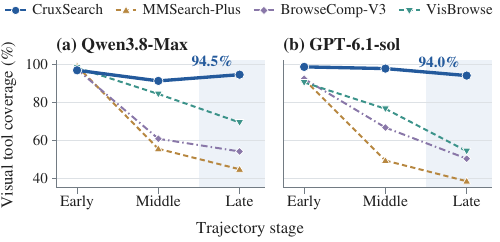}
  \caption{\textbf{Visual tool coverage by trajectory stage.} Each point is the percentage of recorded trajectories with at least one visual tool call in that third.}
  \label{fig:visual-stage-coverage}
\end{figure}

For both models, CruxSearch has the highest share of trajectories with a visual tool call in all three stages (\cref{tab:visual-timing}).
In the final third, coverage is highest on CruxSearch for both models, at 94.0\% for GPT-6.1-sol and 94.5\% for Qwen3.8-Max (\cref{fig:visual-stage-coverage}).

\subsubsection{Cross-Modal Switching}

Both models make the most cross-modal switches per task on CruxSearch
(\cref{tab:visual-timing}). Across all model--benchmark pairs, GPT-6.1-sol
on CruxSearch has the highest per-turn rate (69.5\%).

\begin{figure*}[!t]
  \centering
  \includegraphics[width=\textwidth]{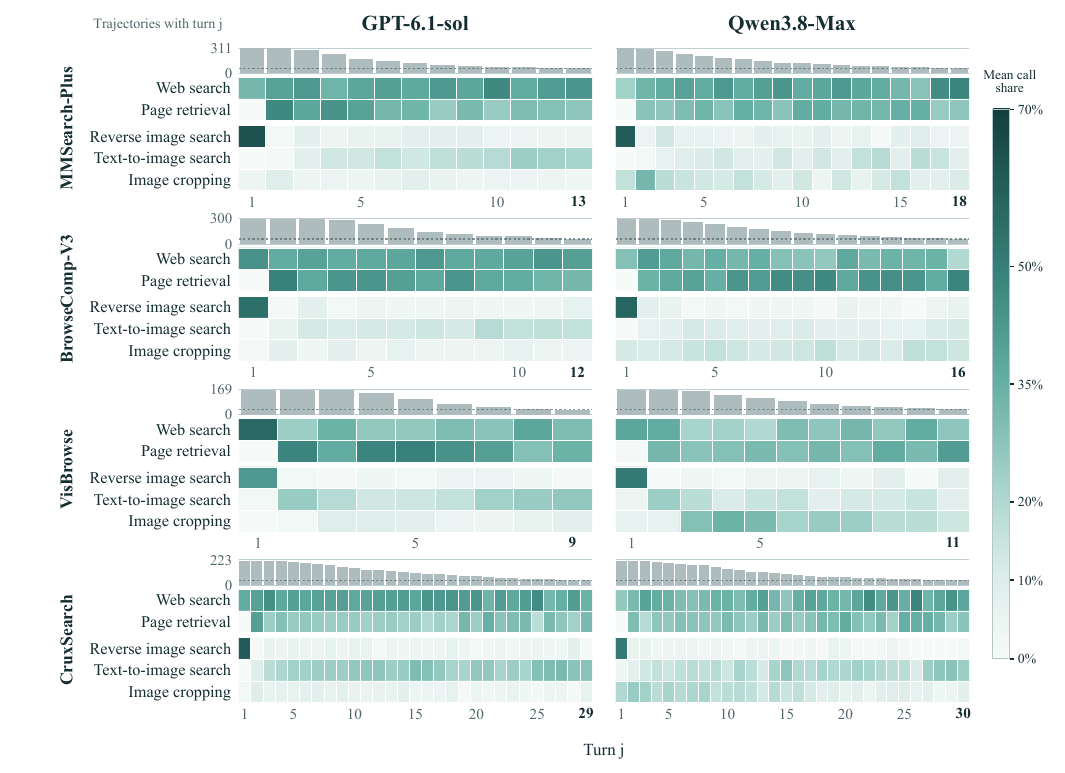}
  \caption{\textbf{Tool-use composition by turn.}
  Heatmaps show the mean within-turn call share of each tool, with equal
  weight per contributing trajectory. Page retrieval denotes webpage
  fetch and summarization. Gray bars indicate the number of
  trajectories reaching each tool-active turn, on a vertical scale of
  0 to the benchmark size. Dashed lines mark 20\% coverage. Panels use
  independent horizontal scales and share a 0--70\% color scale.}
  \label{fig:cruxsearch-tool-usage-by-turn}
\end{figure*}

\subsubsection{Tool-Use Composition by Turn}
The horizontal axis of \cref{fig:cruxsearch-tool-usage-by-turn} indexes
\emph{tool-active turns}: agent turns containing at least one executed call
to a displayed tool, ordered by execution and excluding final-answer turns.
For trajectory $i$, tool-active turn $j$,
and tool $k$, let $c_{i,j,k}$ denote its call count and define
$s_{i,j,k}=c_{i,j,k}/\sum_{\ell}c_{i,j,\ell}$, summing over the five displayed
tools. Each heatmap cell reports the mean $s_{i,j,k}$ over the $n_j$
contributing trajectories. Coverage is $n_j/N$, where $N$ is the benchmark
size. Panels retain the initial sequence of turns with at least 20\%
coverage.

Reverse-image search drops sharply from turn~1 to turn~2 in all eight panels.\enlargethispage{-2\baselineskip}
Averaging the displayed shares equally over shared turns 3--9, CruxSearch has
the highest text-to-image search share for both models (22.4\% versus at most
19.4\% elsewhere for GPT-6.1-sol, and 16.3\% versus 13.3\% for Qwen3.8-Max).
At 20\% coverage, these models reach turns 29 and 30 on CruxSearch, compared
with at most 13 and 18 elsewhere, respectively (\cref{fig:cruxsearch-tool-usage-by-turn}).

%% file: tables/supplement/crux_comparison.tex
\begin{table}[!ht]
\centering\footnotesize
\captionsetup{width=\columnwidth}
\caption{Answer accuracy by crux resolution.}
\label{tab:supp-crux-comparison}
\setlength{\tabcolsep}{3pt}
\begin{tabular*}{\linewidth}{@{\extracolsep{\fill}}llrZ@{}}
\toprule
Model / setting & Crux & Correct & Acc. (\%) \\
\midrule
\suppmodelicon{qwen} Qwen3.8-Max / 16k & Resolved & 44/58 & \textbf{75.9} \\
 & Unresolved & 15/42 & 35.7 \\
\addlinespace[3pt]
\suppmodelicon{claude} Claude-Opus-5.5 / Max & Resolved & 57/79 & \textbf{72.2} \\
 & Unresolved & 11/21 & 52.4 \\
\bottomrule
\end{tabular*}
\end{table}

%% file: tables/supplement/reasoning_attribution.tex
\begin{table}[!ht]
\centering\small
\captionsetup{width=\columnwidth}
\caption{Visual reasoning classifications for GPT-6.1-sol's gains from Low to Max.}
\label{tab:supp-reasoning-attribution}
\setlength{\tabcolsep}{2pt}
\begin{tabular*}{\linewidth}{@{\extracolsep{\fill}}lrrrr@{}}
\toprule
Family & $n$ & A-dominant & B-dominant & A+B \\
\midrule
Clue Unification & 18 & 9 & 5 & 4 \\
Reduction & 8 & 4 & 3 & 1 \\
X-View Closure & 4 & 2 & 1 & 1 \\
Correction & 9 & 8 & 0 & 1 \\
\midrule
Total & 39 & 23 & 9 & 7 \\
\bottomrule
\end{tabular*}
\end{table}

%% file: sections/98.Case_Study.tex
\section{Paired Trajectory Analysis of Reasoning-in-the-Loop}
\label{sec:paired-trajectory-analysis}

Six same-model pairs trace incorrect-to-correct transitions from
\cref{sec:supp-paired-outcomes}, grouped by the mechanisms in
\cref{sec:supp-visual-mechanisms}. They cover all four task families, with
two pairs each from Qwen3.8-Max, GPT-6.1-sol, and Claude-Opus-5.5.
For Qwen3.8-Max, Low and Max denote nominal budgets of 4,096 and
262,144 tokens.

\subsection{Reasoning-Guided Evidence Acquisition (A-dominant)}
\label{sec:paired-a-primary}

\begin{figure*}[p]
  \centering
  \includegraphics[width=\textwidth,height=0.90\textheight,keepaspectratio]{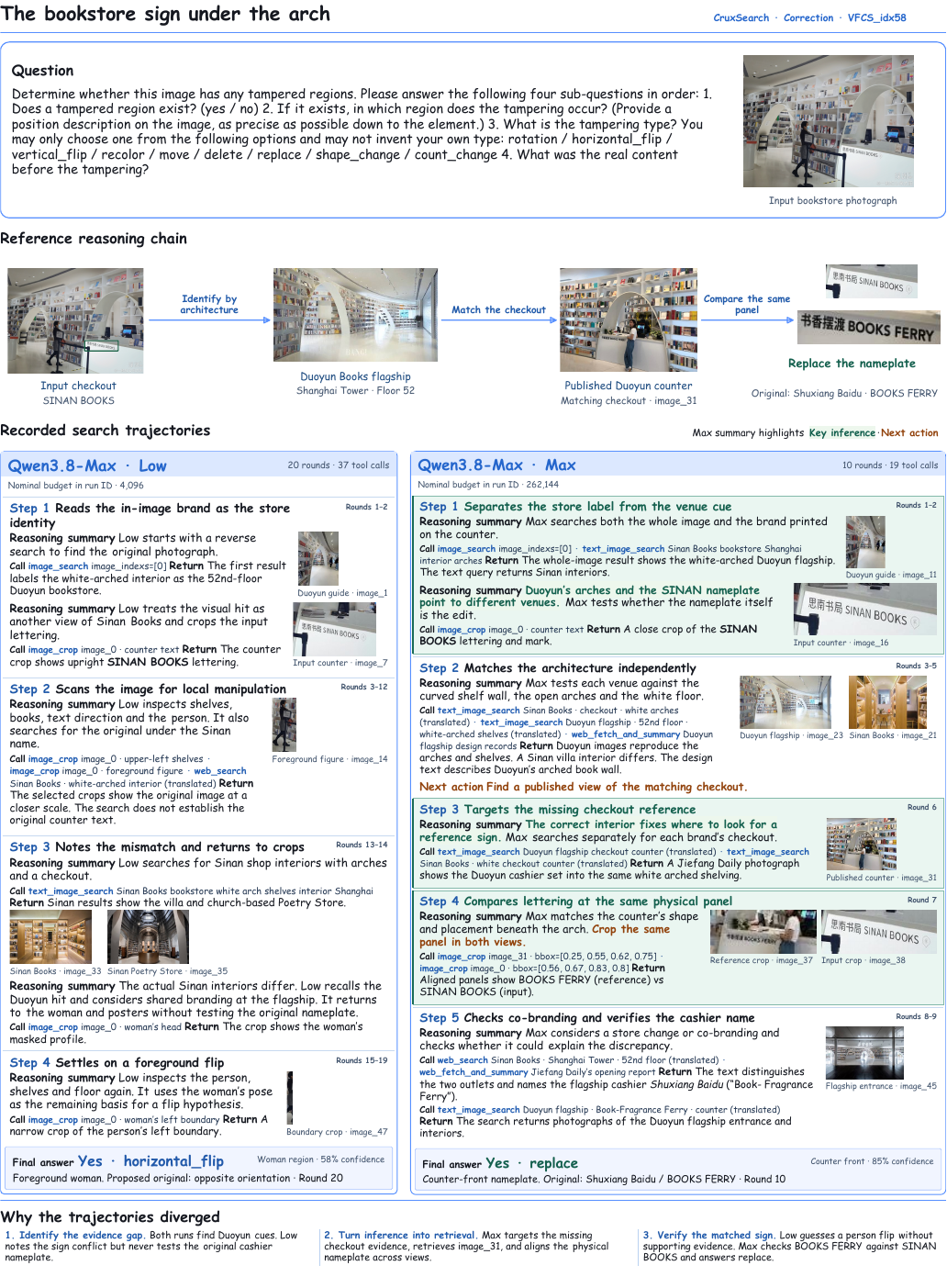}
  \caption{\textbf{A-dominant: retrieving a matching checkout (Correction).}
  At Max, Qwen3.8-Max verifies the original \textsc{Books Ferry} nameplate in a
  published photograph of the same Duoyun Books checkout.}
  \label{fig:traj-vfcs58}
\end{figure*}

In the bookstore task (\cref{fig:traj-vfcs58}), both Qwen3.8-Max settings
receive a search result identifying Duoyun Books, while the input
nameplate reads \textsc{Sinan Books}. Low notices the mismatch but
proposes flipping a foreground person. Max uses the mismatch to retrieve
a published image of the same checkout, aligns the panels, and verifies
that the original \textsc{Books Ferry} (Shuxiang Baidu) nameplate was replaced.

\begin{figure*}[p]
  \centering
  \includegraphics[width=\textwidth,height=0.90\textheight,keepaspectratio]{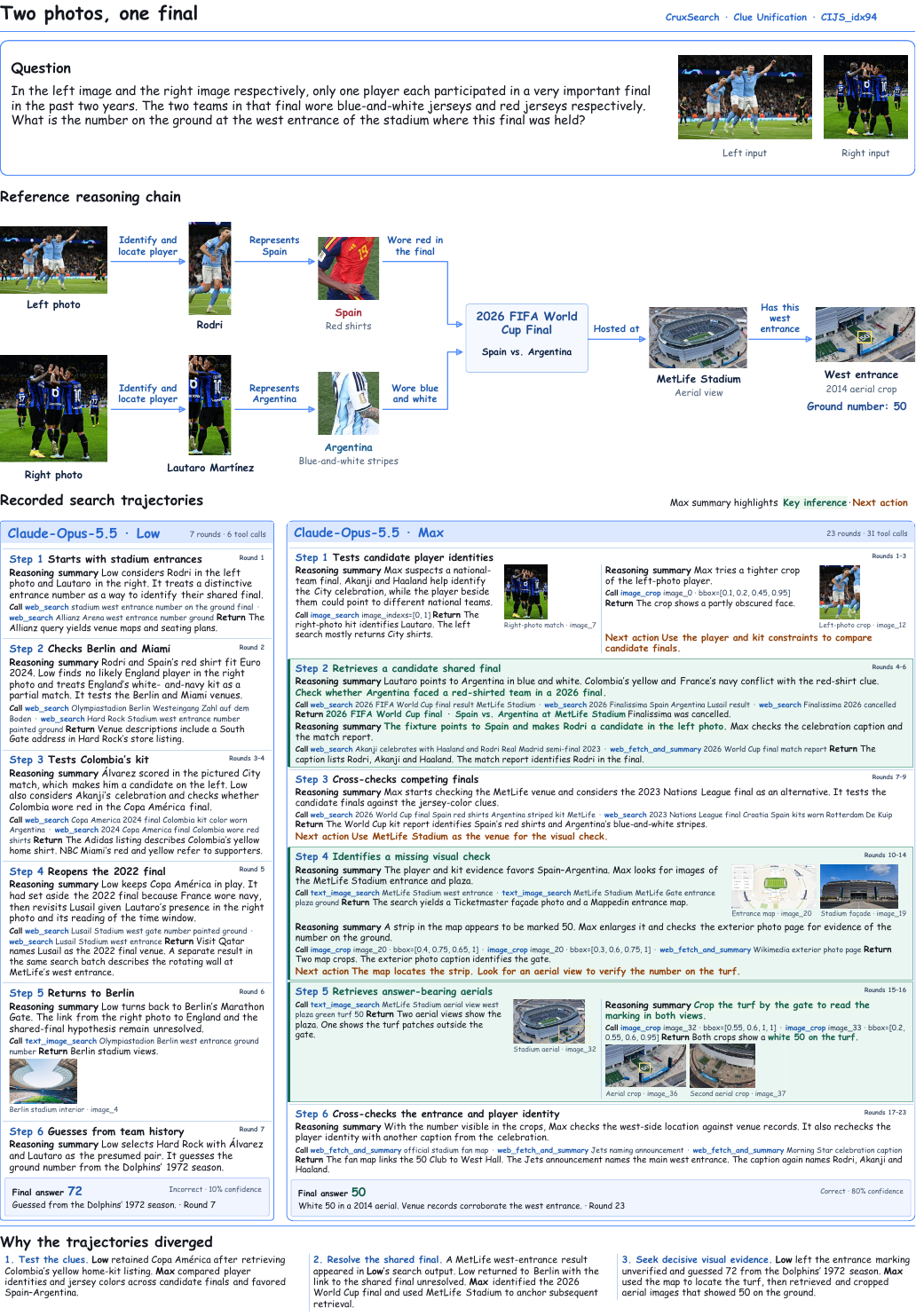}
  \caption{\textbf{A-dominant: locating the west entrance (Clue Unification).}
  Claude-Opus-5.5 Max uses a MetLife Stadium entrance map to locate an
  aerial view showing the ground marking \textsc{50}.}
  \label{fig:traj-cijs94}
\end{figure*}

In the football task (\cref{fig:traj-cijs94}), Claude-Opus-5.5 Max uses
player and kit clues to identify the shared final and its venue,
MetLife Stadium. An entrance map guides it to aerial views showing
\textsc{50} at the west entrance. Low's search also returns a MetLife
entrance result, but Low leaves the venue link and the marking unverified
and guesses \textsc{72} from team history.

\subsection{Reasoning over Visual Observations (B-dominant)}
\label{sec:paired-b-primary}

\begin{figure*}[p]
  \centering
  \includegraphics[width=\textwidth,height=0.90\textheight,keepaspectratio]{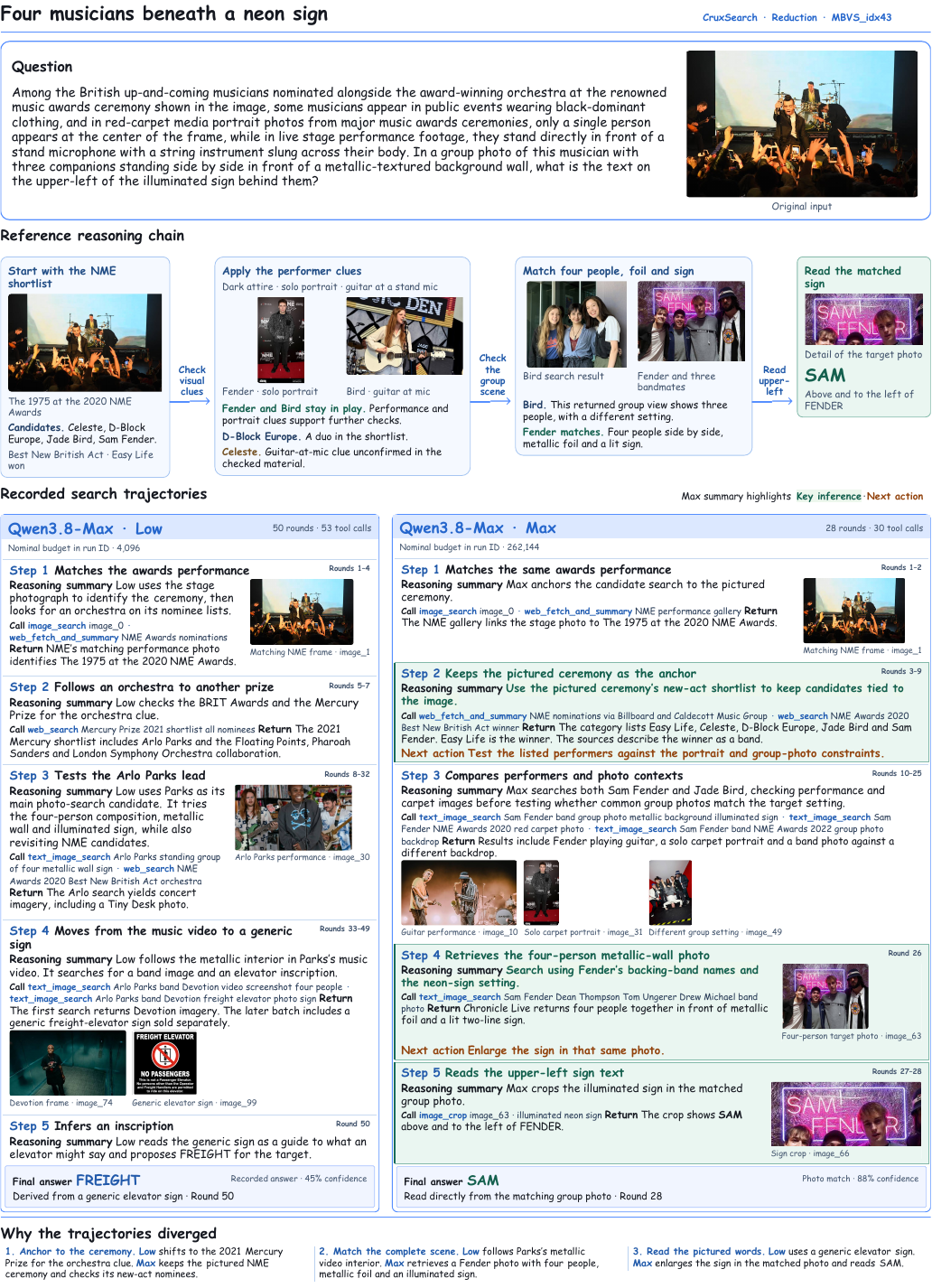}
  \caption{\textbf{B-dominant: matching the group photograph (Reduction).}
  At Max, Qwen3.8-Max verifies the four-person group, metallic wall, and
  illuminated sign in a Sam Fender photograph, then reads \textsc{Sam}.}
  \label{fig:traj-mbvs43}
\end{figure*}

In the musician task (\cref{fig:traj-mbvs43}), both Qwen3.8-Max settings
identify the NME ceremony. Low pursues other awards and performers, then
reads \textsc{Freight} from an unrelated elevator sign. Max compares
NME nominees' portraits and performances, verifies the four-person
grouping, metallic wall, and illuminated sign in a Sam Fender photograph,
and reads \textsc{Sam} on the sign.

\begin{figure*}[p]
  \centering
  \includegraphics[width=\textwidth,height=0.90\textheight,keepaspectratio]{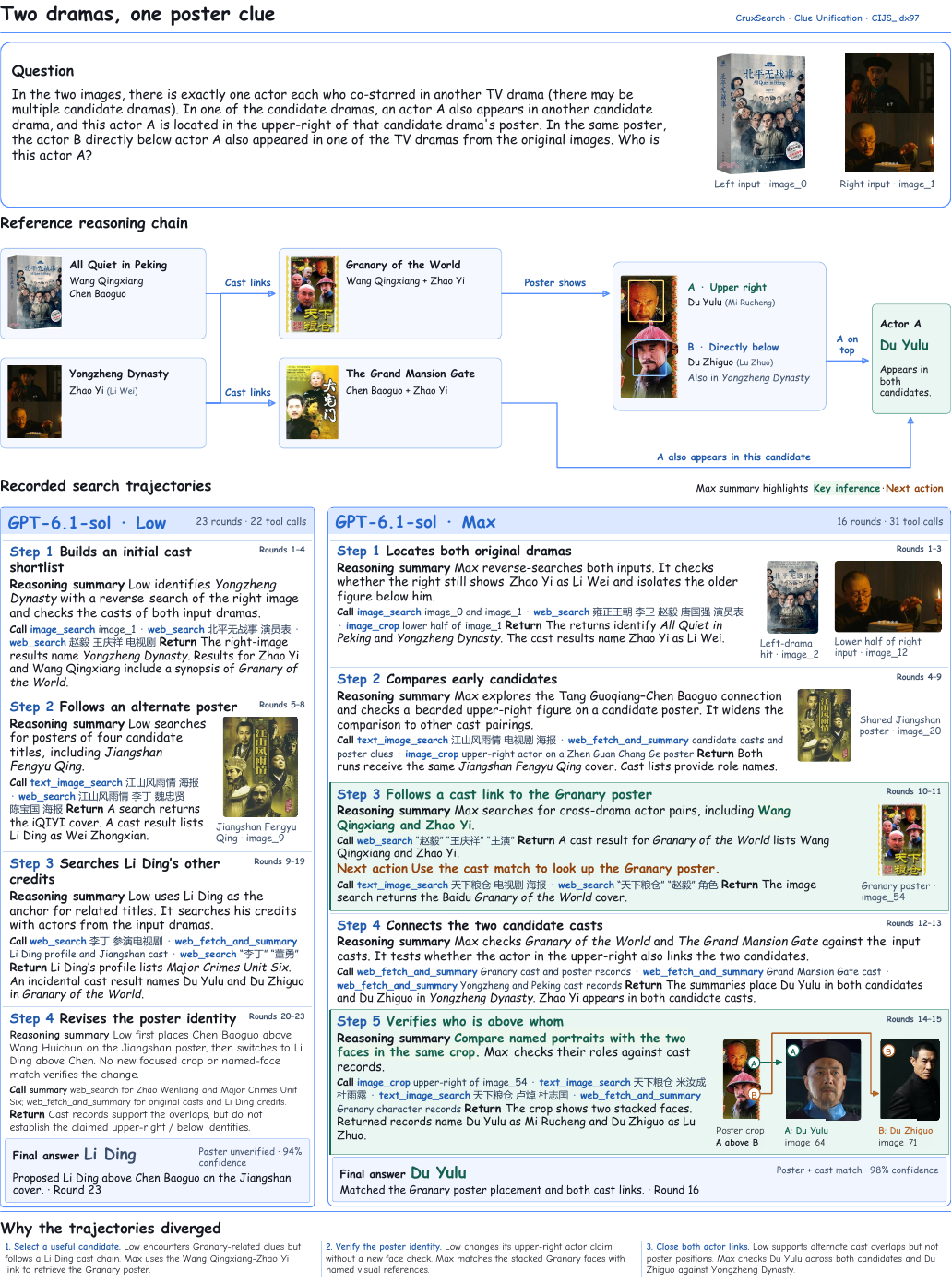}
  \caption{\textbf{B-dominant: matching cast records to poster faces (Clue Unification).}
  GPT-6.1-sol Max verifies that Du Yulu appears above Du Zhiguo on the
  \emph{Granary of the World} poster and checks both actors' cast links.}
  \label{fig:traj-cijs97}
\end{figure*}

In the actor task (\cref{fig:traj-cijs97}), GPT-6.1-sol Max follows the
cast overlap to \emph{Granary of the World}, matches the poster faces
against named portraits, and verifies that Du Yulu appears above
Du Zhiguo. Cast records link Du Yulu to \emph{The Grand Mansion Gate}
and Du Zhiguo to \emph{Yongzheng Dynasty}. Low pursues a Li Ding-centered
chain and revises its proposed poster identities, leaving the face
matches unverified.

\subsection{Coupled Evidence Acquisition and Visual Inference (A+B)}
\label{sec:paired-ab-joint}

\begin{figure*}[p]
  \centering
  \includegraphics[width=\textwidth,height=0.90\textheight,keepaspectratio]{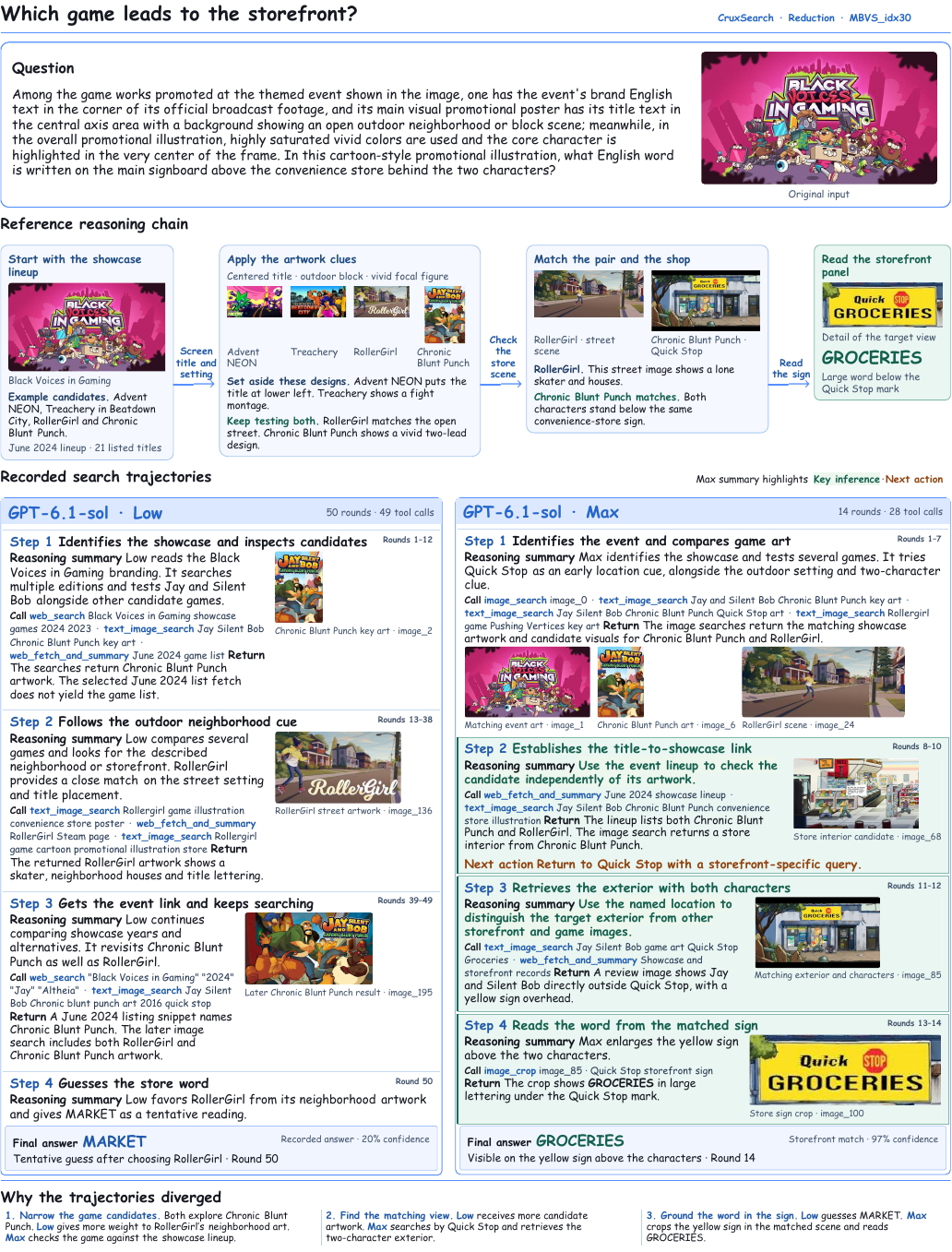}
  \caption{\textbf{A+B: identifying the Quick Stop storefront (Reduction).}
  GPT-6.1-sol Max uses the game and artwork clues to retrieve a matching
  exterior, then crops the sign to read \textsc{Groceries}.}
  \label{fig:traj-mbvs30}
\end{figure*}

In the game-art task (\cref{fig:traj-mbvs30}), both GPT-6.1-sol settings
find \emph{Jay and Silent Bob: Chronic Blunt Punch} and \emph{RollerGirl}.
Max uses the showcase lineup and artwork clues to identify Quick Stop.
It retrieves an exterior showing both characters under a yellow sign
and crops the sign to read \textsc{Groceries}. Low favors
\emph{RollerGirl}'s neighborhood imagery and tentatively answers
\textsc{Market}.

\begin{figure*}[p]
  \centering
  \includegraphics[width=\textwidth,height=0.90\textheight,keepaspectratio]{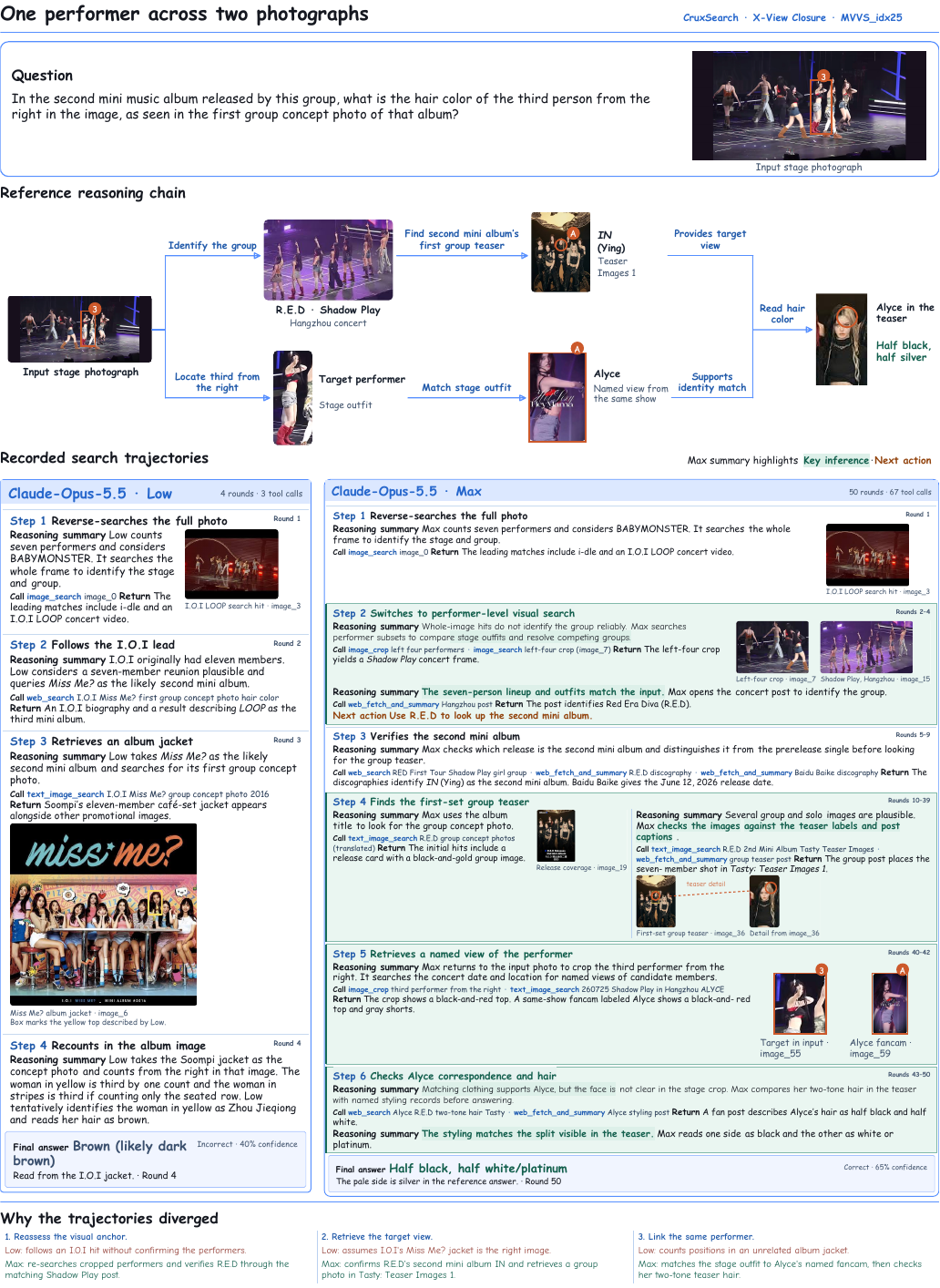}
  \caption{\textbf{A+B: matching a performer across images (X-View Closure).}
  Claude-Opus-5.5 Max links the stage performer to Alyce and reads her
  two-tone hair in the \emph{IN} group teaser.}
  \label{fig:traj-mvvs25}
\end{figure*}

In the performer task (\cref{fig:traj-mvvs25}), Claude-Opus-5.5 Max uses
performer crops to identify R.E.D and retrieves the first-set group
teaser for \emph{IN}. The stage outfit matches a named same-concert image
of Alyce. Max locates her in the teaser and reads half-black,
half-white/platinum hair. Low follows an I.O.I lead to an unrelated album jacket and
reports brown hair.

\makeatletter
\setlength{\@dblfptop}{0pt}
\makeatother

%% file: sections/92_failure_classification_prompt.tex
\subsection{Failure Classification Protocol}
\label{sec:failure-classification-prompt}
The judge assigns each incorrect response in the analysis one primary failure category (F1--F5) using the decision rules summarized in \cref{fig:supp-failure-prompt}.

\paragraph{F1: Perception failure.}
The agent's primary error is misreading or mislocalizing visual information required by the task. Examples include errors in reading attributes or text, locating objects or regions, interpreting spatial relations or scene composition, and distinguishing visually similar candidates.

\paragraph{F2: Search strategy failure.}
The agent has identified the correct clue or intermediate entity, but an ineffective search or verification strategy prevents it from obtaining reliable evidence. Failures can arise from the choice of search modality, query, search path, retrieval depth, tool invocation, result filter, or verification procedure.

\paragraph{F3: Reasoning drift.}
The agent makes an incorrect inference or adopts an unsupported assumption about an intermediate entity, attribute, or relationship. It carries that error into later reasoning or searches, diverting them from the task objective.

\paragraph{F4: Entity alignment failure.}
The agent retrieves relevant evidence but associates it with the wrong entity, object, image, source, version, viewpoint, or time instance.

\paragraph{F5: Evidence integration failure.}
The agent obtains the necessary evidence and aligns it sufficiently with the target, but fails to combine evidence, resolve conflicts, assess sufficiency, extract the requested field, or formulate the final answer.

\paragraph{Causal attribution and evidence.}
The judge reviews the actual trajectory in execution order and classifies the earliest error that causally explains the failure. It cites evidence from that trajectory and states when direct support is insufficient. Its rationale identifies the failure stage, explains the causal impact, and distinguishes the selected category from the closest alternative.
The judge accepts alternative paths that recover reliable evidence consistent with the reference.

\paragraph{Inputs.}
The input contains the task identifier, model name, Gold Trajectory, Gold Evidence, and Actual Trajectory.
Reference material can include construction or validation reasoning chains, edit metadata, successful model trajectories, or the reference answer alone.
We prepare the Actual Trajectory input as a text summary that retains the first message, the last four messages, and two messages containing failure-related keywords.
Images are represented by placeholders containing their identifiers and titles.

%% file: sections/91_system_prompt.tex
\subsection{Agent System and User Prompts}
\begin{figure}
\centering
\includegraphics[width=\textwidth,height=.83\textheight,keepaspectratio]{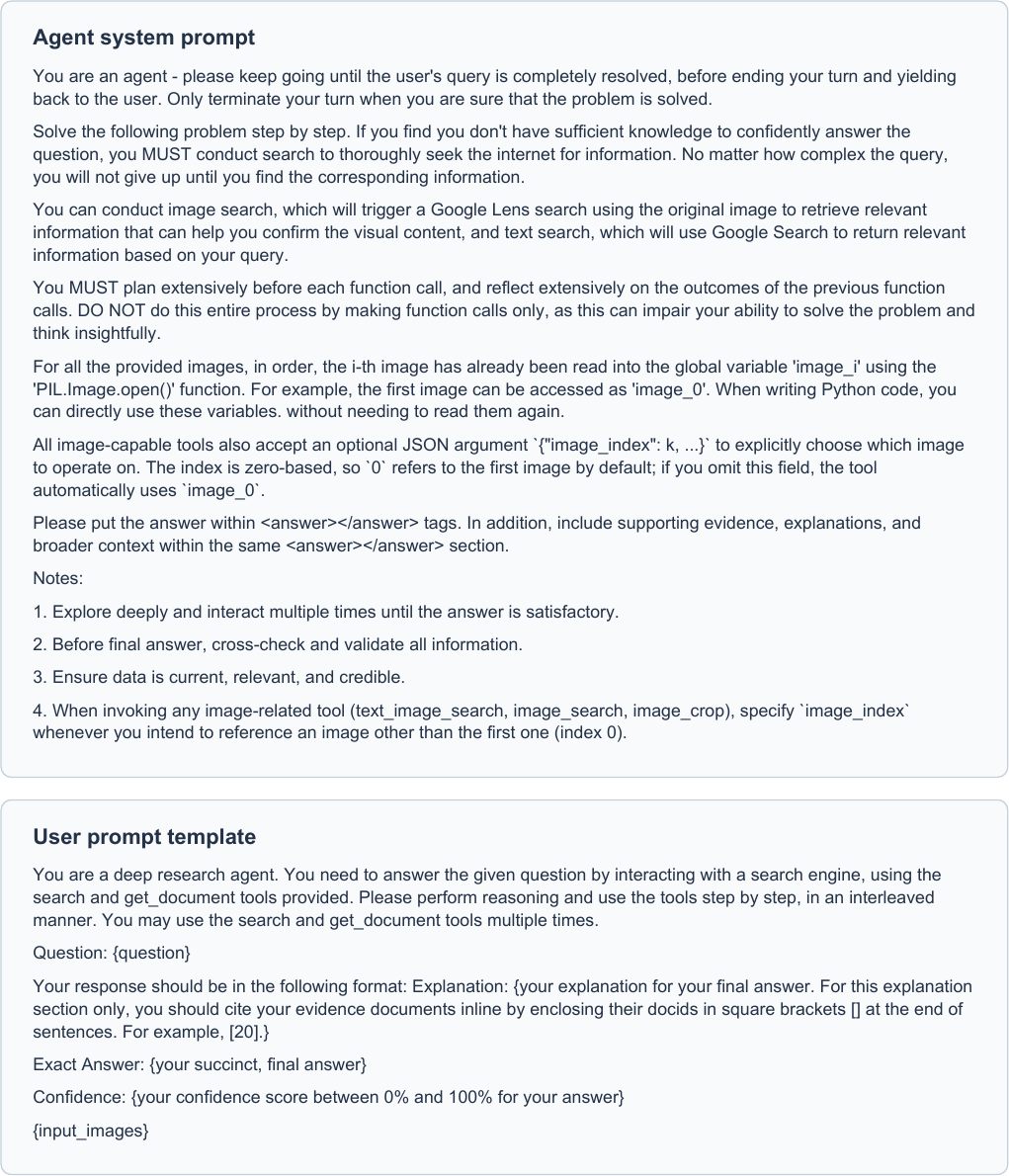}
\caption{Agent system and user prompts. The task question and input images are represented by placeholders.}
\label{fig:supp-agent-prompt}
\end{figure}

The system prompt specifies search behavior and image indexing. The user prompt supplies the question, input images, and response format (\cref{fig:supp-agent-prompt}). The corresponding tool definitions are listed in \cref{tab:supp-agent-tools}.

%% file: sections/98_judge_prompt.tex
\subsection{Judge Answer-Correctness Prompt}
\label{sec:supp-judge-prompt}
\begin{figure}
\centering
\includegraphics[width=\textwidth]{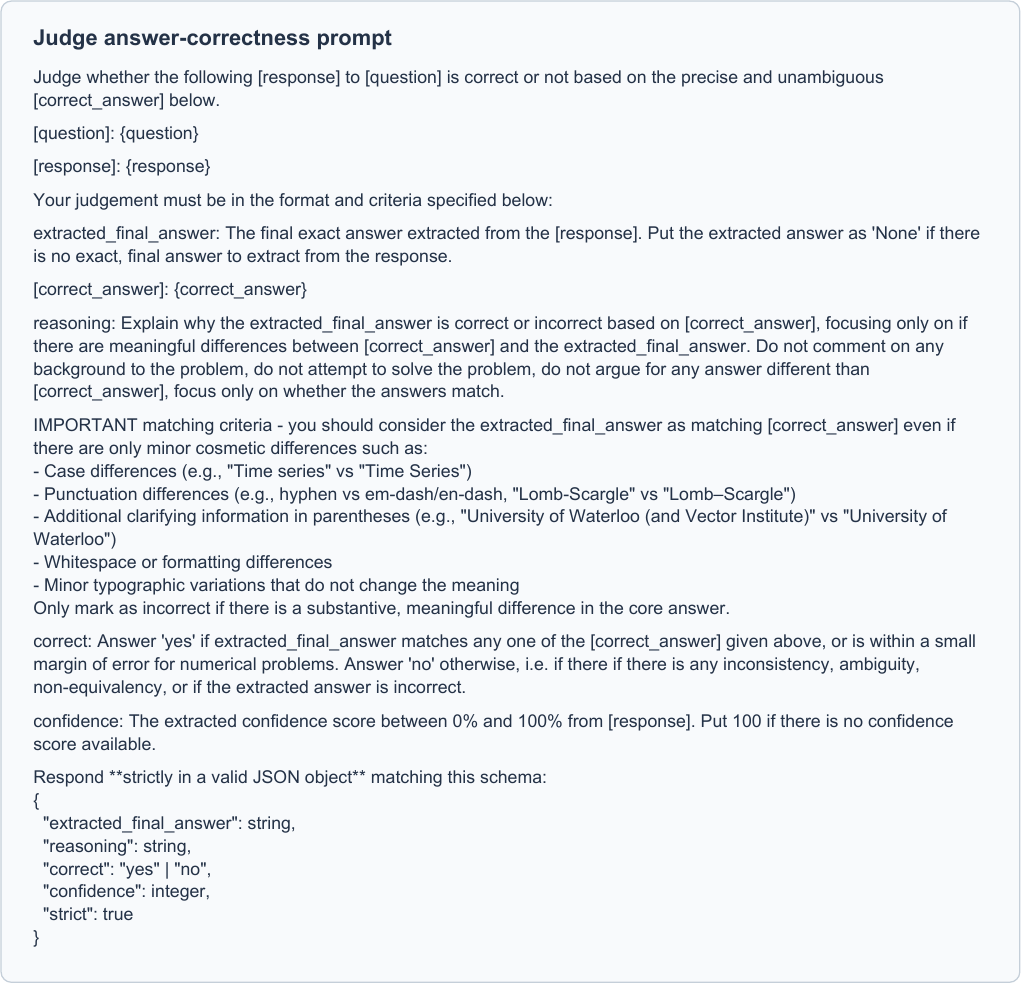}
\caption{Answer-correctness prompt. At temperature~0, the judge scores the agent's response against the accepted reference answers for the question.}
\label{fig:supp-judge-prompt}
\end{figure}

%% file: sections/99_crux_judge_prompt.tex
\subsection{Crux-Resolution and Correction Diagnostic Prompts}
\label{sec:supp-crux-judge-prompt}
\begin{figure}
\centering
\includegraphics[width=\textwidth,height=.83\textheight,keepaspectratio]{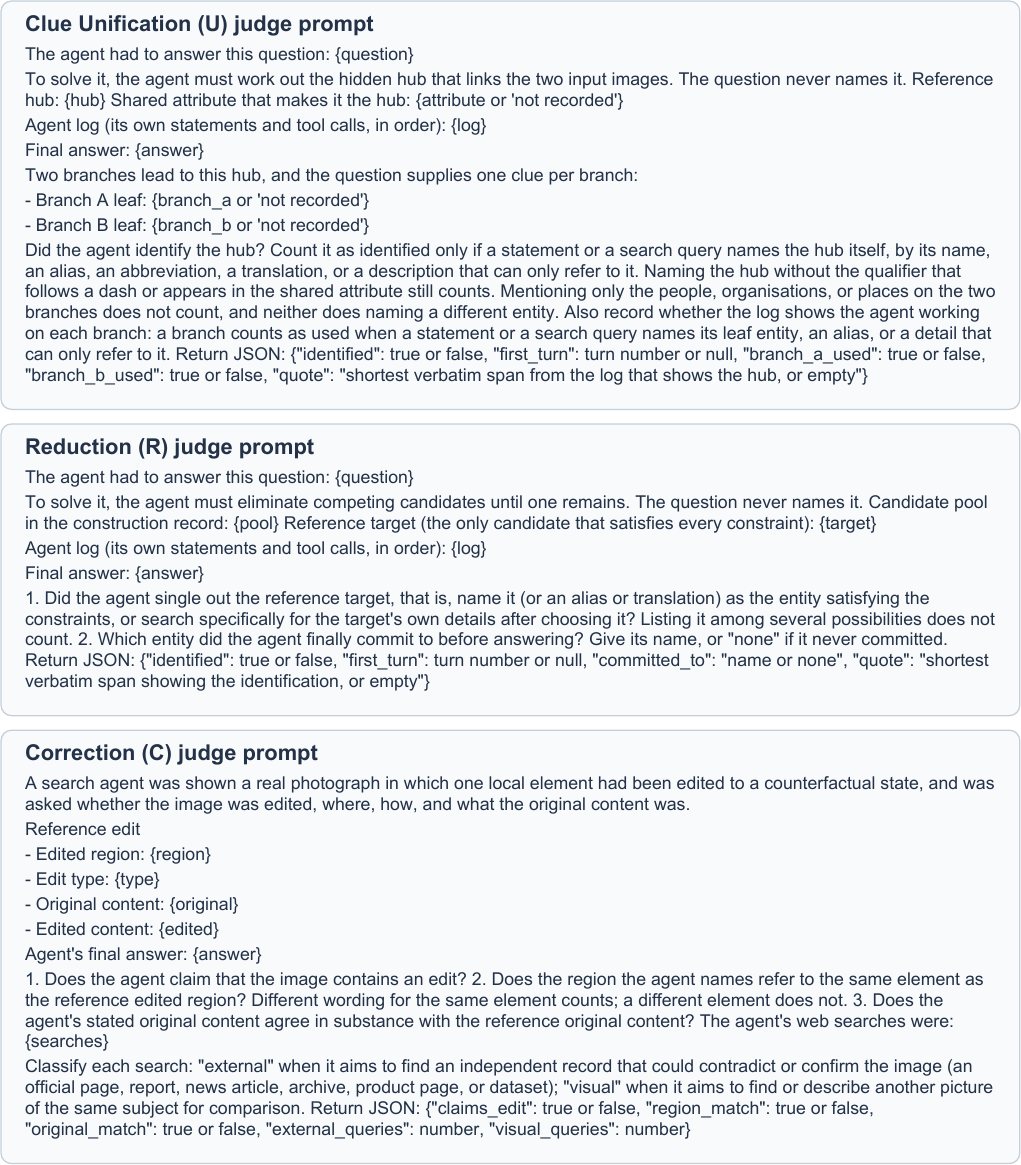}
\caption{Crux-resolution prompts for Clue Unification (U) and Reduction (R), and the edit diagnostic prompt for Correction (C). Qwen3.8-Max runs these prompts at temperature~0 with thinking disabled and a 6,000-token output limit. Its annotations agree with DeepSeek-v4-Pro-0813 on 222 of 255 trajectories (87.1\%) from Qwen3.8-Max at the 4k and 16k budgets.}
\label{fig:supp-crux-judge-prompt}
\end{figure}

%% file: sections/92_failure_prompt_figure.tex
\subsection{Failure-Classification Judge Prompt}
\begin{figure}
\centering
\includegraphics[page=1,width=\textwidth,height=.88\textheight,keepaspectratio]{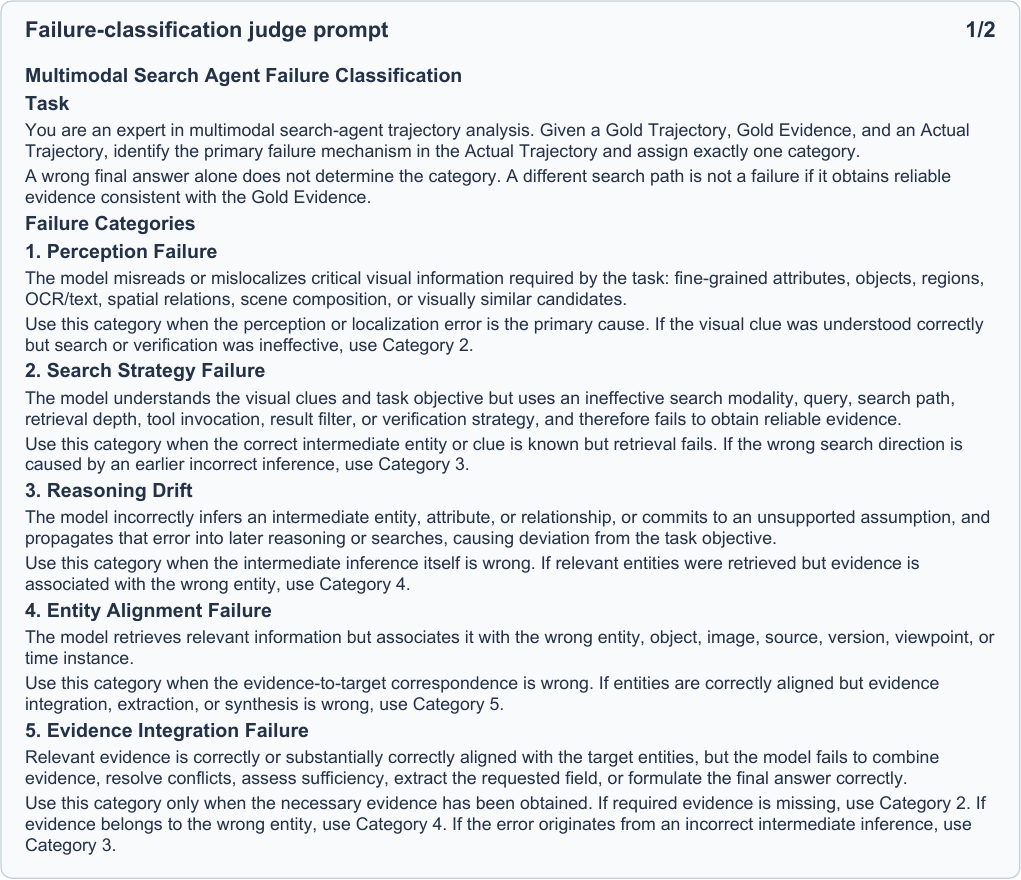}
\caption{Failure-classification judge prompt (abridged). Task and failure categories.}
\label{fig:supp-failure-prompt}
\end{figure}

\clearpage
\begin{figure}
\ContinuedFloat
\centering
\includegraphics[page=2,width=\textwidth,height=.88\textheight,keepaspectratio]{fig/appendix/failure-classification-prompt.pdf}
\caption[]{Failure-classification judge prompt (continued). Decision rules, output schema, and input template.}
\end{figure}